# Reusable self-supervised multimodal foundation model for clinical prediction across hospital decision points

Behrooz Mamandipoor, MS[1]; Martin Krause, MD[1,2]; Brian H. Park, MD, MS[1]; Isabella Shen[3]; Rodney A. Gabriel, MD, MAS[1]

[1]Division of Perioperative Informatics, Department of Anesthesiology, University of California, San Diego, La Jolla, CA, USA

[2]Division of Critical Care Medicine, Department of Anesthesiology, University of California, San Diego, La Jolla, CA, USA

[3]Department of Computer and Information Science, University of Pennsylvania, Pennsylvania, PA, USA

**Corresponding author:** Rodney A. Gabriel, Email: ragabriel@health.ucsd.edu

## Abstract

Clinical prediction models often rely on information from the current encounter and may not fully use the longitudinal patient record. We investigated whether self-supervised representations of patient history could provide reusable predictive information at three inpatient decision points: hospital admission, intensive care unit (ICU) admission, and hospital discharge. In this retrospective study, we analyzed 546,028 hospital admissions from 223,452 patients using MIMIC-IV and MIMIC-CXR. We pretrained two main Transformer encoders without outcome labels using a masked-token objective: (1) Codes-only, which included diagnoses, procedures, medications, and ICU procedure events; and (3) Multimodal, which additionally included laboratory measurements, chest radiographs, and their associated reports. Across 21 prediction tasks, we compared models combining the frozen history representations with decision-specific reference variables. Mean AUROC at hospital admission, ICU admission, and hospital discharge increased from 0.731, 0.754, and 0.831 with Codes-only to 0.795, 0.817, and 0.837 with Multimodal, respectively. The corresponding mean AUPRC increased from 0.410, 0.469, and 0.443 to 0.509, 0.552, and 0.459. Outcome-specific fine-tuning of the Multimodal encoder yielded higher AUROC and AUPRC point estimates than the frozen probe for 20 of 21 prediction tasks. Multitask fine-tuning reduced the number of fine-tuned models from 21 to three, with modest performance losses for several outcomes. These findings support self-supervised learning from multimodal longitudinal patient records as an approach for generating reusable representations for clinical prediction across different stages of hospitalization.

## 1 Introduction

Clinical decisions at hospital admission, intensive care unit (ICU) admission, and hospital discharge require different assessments of risk. These include the likelihood of deterioration and organ support during hospitalization and the risk of readmission or death after discharge. Prediction models for these outcomes draw on information available at the intended prediction time, including current-encounter measurements, comorbidities, and prior healthcare use [1–4]. Longitudinal electronic health records (EHRs) place these observations in the context of earlier admissions, treatments, and investigations. Learning representations of this history offers a way to use information accumulated over time across multiple clinical prediction tasks [5–7].

Self-supervised pretraining provides a way to learn these representations before fitting models for specific outcomes. Studies of structured EHRs have explored Transformer-based models, including BEHRT, Med-BERT, CEHR-BERT, and CORE-BEHRT [8–11], as well as state-space modeling with EHRMamba [12], recurrent language modeling with CLMBR [13], and time-to-event pretraining with MOTOR [14]. Generative approaches have modeled patient trajectories [15], timelines of concepts extracted from clinical narratives [16], and future disease outcomes from structured records [17]. NYUTron has further demonstrated prediction from unstructured clinical notes [18]. These approaches provide several ways to learn from patient records, with different choices of input data, pretraining objectives, and downstream adaptation. Reusable EHR representations have already been evaluated across clinical tasks. CLMBR demonstrated that a pretrained encoder could generate representations for downstream prediction at admission and discharge time [13]. Subsequent work showed that frozen representations could improve prediction and robustness to temporal distribution shift in the settings evaluated [19], and reviews have emphasized the need for systematic evaluation of EHR foundation models [20]. This evidence establishes a basis for examining how the value of a reusable representation depends on the information included and the clinical setting in which it is used.

Building on these studies, we focused on how richer patient histories contribute to prediction across specific inpatient clinical decision points. Combining complementary sources of patient data is a central motivation for generalist medical AI [21]. For longitudinal EHR representations, this motivates evaluating whether adding laboratory values and paired images and reports improves prediction beyond coded histories, and how these contributions vary across key inpatient decision points: hospital admission, ICU admission, and hospital discharge. Comparing frozen use with outcome-specific fine-tuning and multitask fine-tuning can further establish the benefit of adapting the encoder to the prediction tasks.

We studied these questions across 546,028 hospital admissions using structured records from MIMIC-IV [22] and available chest radiographs and reports from MIMIC-CXR [23]. We pretrained encoders with a Transformer backbone and masked-token objective on histories eligible at hospital admission, ICU admission, and hospital discharge. The Codes-only encoder included diagnoses, procedures, medications, and ICU procedure events. The multimodal encoder additionally included laboratory measurements and chest radiographs with their associated reports, represented using frozen image and text embeddings from MedSigLIP [24], a medical adaptation of SigLIP [25]. To examine the incremental value of imaging and reports, we additionally evaluated an encoder that combined coded events with laboratory measurements. Within each modality setting, the pretrained encoder generated a history representation from the information eligible at each prediction point.

Across 21 prediction tasks, we evaluated frozen representations both as the sole inputs to prediction models and as additions to anchor-specific reference variables. Our primary comparisons measured incremental predictive value over the reference models and the changes associated with adding laboratory values and paired images and reports under a common evaluation framework. We also compared frozen use with outcome-specific fine-tuning and multitask fine-tuning of the multimodal encoder. Finally, we examined whether the learned embedding space reflected clinical record types, relationships between diagnosis categories, laboratory-value ordering, visit order, and contextual categories.

# 2 Methods

## Data sources

Our institutional review board (Human Research Protections Program) deemed this study exempt from informed consent due to the retrospective and de-identified nature of the data. We used MIMIC-IV for structured hospital records [22] and MIMIC-CXR for chest radiographs and their associated textual reports [23]. Both datasets contain de-identified records from Beth Israel Deaconess Medical Center in Boston, Massachusetts. The MIMIC-IV hospital records covered 2008–2022, whereas MIMIC-CXR covered 2011–2016. We included all hospital admissions available in the study database, with outcome-specific eligibility applied at each prediction point.

## Prediction anchors and temporal eligibility

We defined a prediction point as an anchor and evaluated three anchors: (1) hospital admission, (2) ICU admission, and (3) hospital discharge. The prediction unit was a hospital admission at the hospital-admission anchor, an ICU stay at the ICU-admission anchor, and a live hospital discharge at the hospital-discharge anchor. Input eligibility was defined separately for each anchor. Events had to occur strictly before hospital admission or ICU admission, whereas events occurring up to and including hospital discharge were eligible at hospital discharge anchor. **Figure 1a** summarizes the anchors and their corresponding input windows.

**a)**

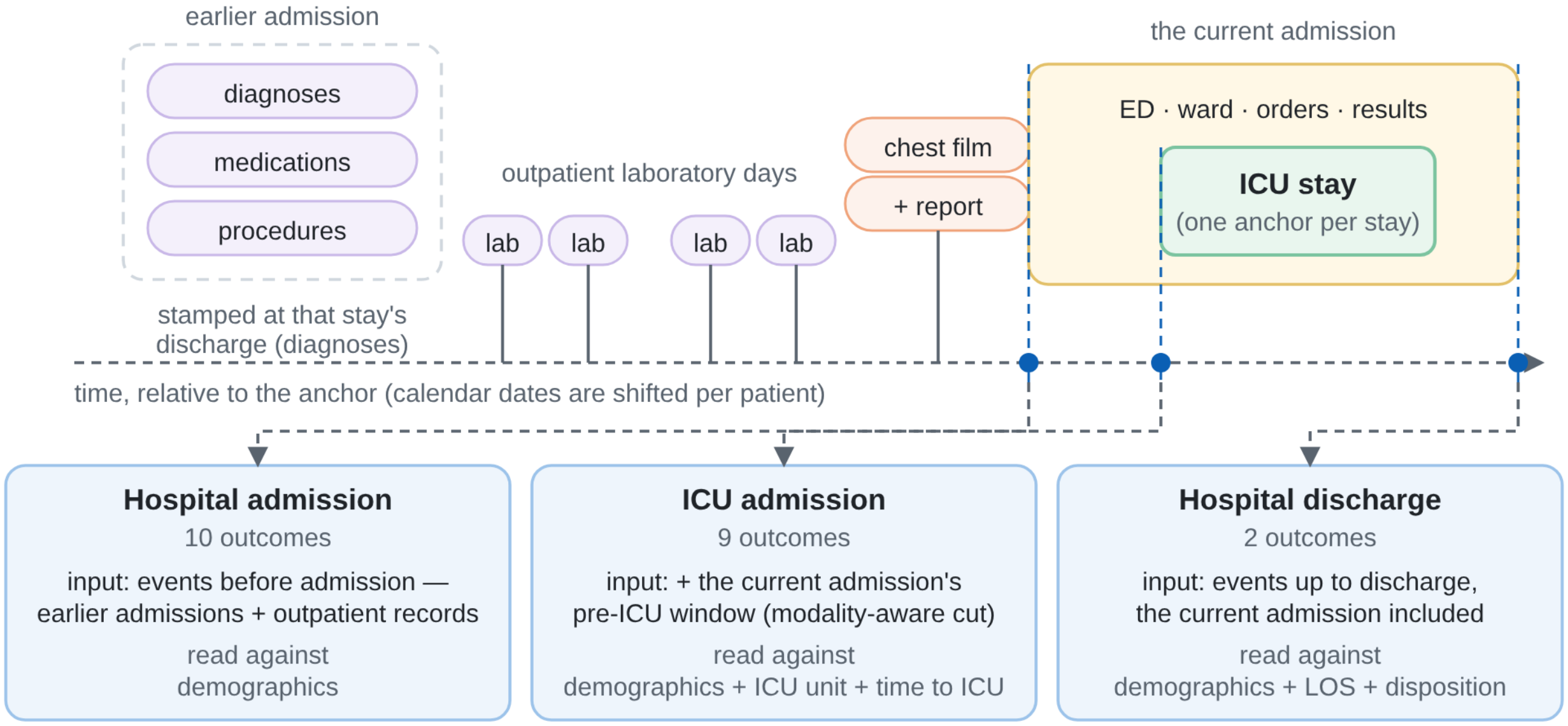

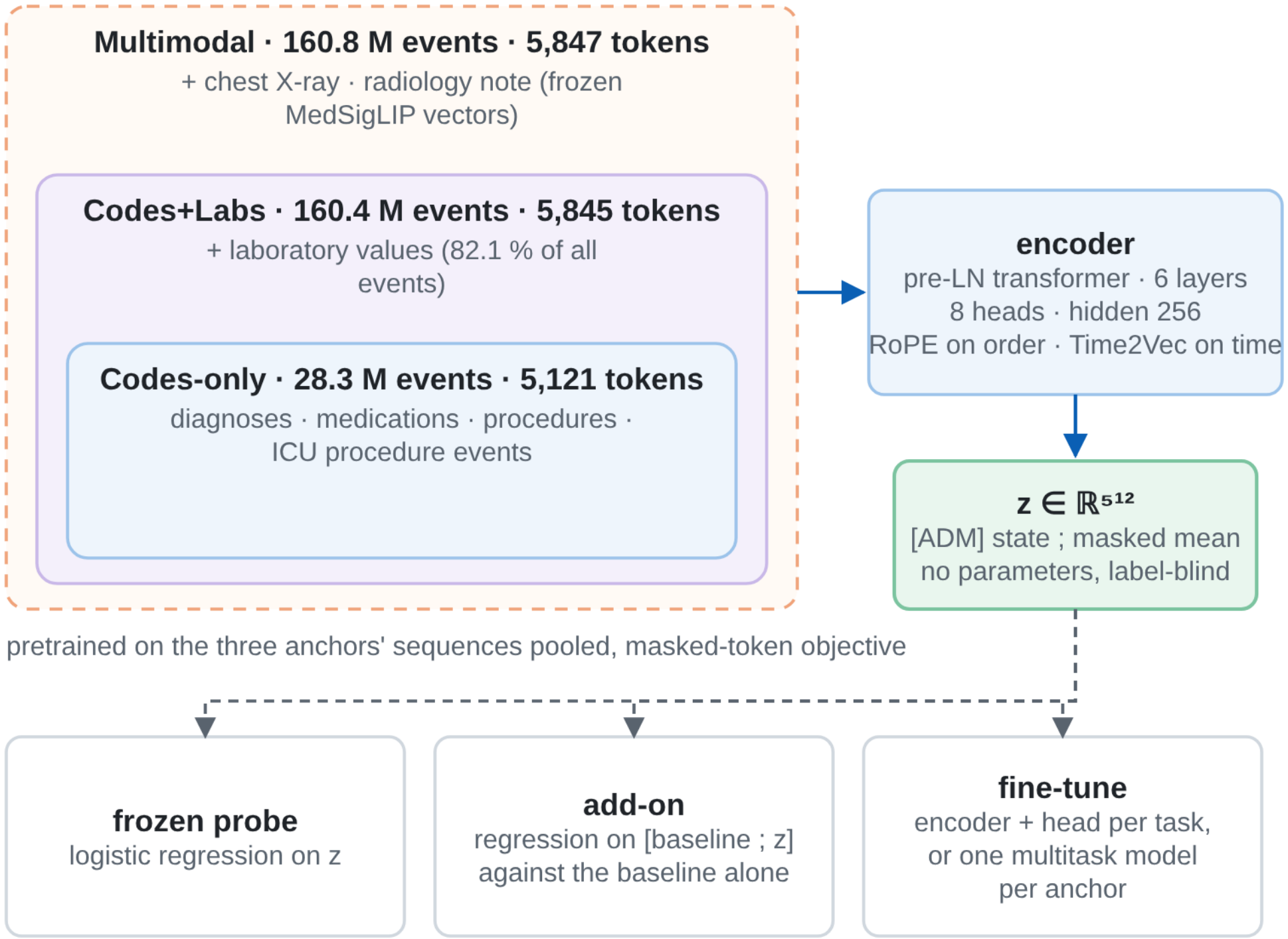

**b)**

**Figure 1 | Study overview: the patient record, the anchors, and the encoders.**

a) Schematic representation of one patient’s longitudinal record on a relative time axis, including an earlier hospital admission with diagnoses, medications, and procedures, outpatient laboratory measurements, a chest radiograph and its report, and the current admission with an ICU stay. The figure shows the three prediction anchors and their corresponding temporal input windows. At hospital admission, the model reads events before the admission time, including earlier admissions and records not linked to any admission. At ICU admission, the model additionally reads the current admission up to ICU entry. At hospital discharge, the model reads all events up to and including discharge, including the full index admission. Each anchor also indicates the number of curated outcomes evaluated at that decision point. b) Lineage of the three encoders of Codes-only, Codes+Labs, and Multimodal showing the modalities, event types, and vocabularies included in each model. The panel also illustrates the encoder output, a 512-dimensional history vector, and the three ways this vector was used: as input to a frozen linear probe, as an additional feature set combined with a reference model, and as the starting point for end-to-end fine-tuning.

## Outcomes

For the hospital admission decision point, the main evaluation included ten outcomes: in-hospital mortality, hospital length of stay longer than 7 days, any ICU admission during the index hospitalization, and seven ICU-related outcomes. These ICU-related outcomes were invasive mechanical ventilation, any mechanical ventilation, acute respiratory distress syndrome (ARDS), circulatory failure, myocardial infarction, acute kidney injury, and renal replacement therapy. These outcomes were evaluated among hospital admissions with an ICU stay.

For the ICU admission decision point, we evaluated nine outcomes: ICU mortality, ICU length of stay longer than 7 days, and the same seven ICU-related outcomes previously described.

For the hospital discharge decision point, we evaluated readmission within 30 days and death within 30 days after discharge among patients discharged alive. Eligibility was determined separately for each outcome. Death without a preceding readmission was classified as negative for readmission.

## Modalities and tokenization

The records were represented as patient-specific, time-ordered event streams spanning seven event types: diagnoses, procedures, medications, ICU procedure events, laboratory measurements, chest images, and radiology reports. We trained two main encoders using the same Transformer backbone and pretraining procedure: (1) a Codes-only encoder that included diagnoses, procedures, medications, and ICU procedure events, and; (2) a multimodal encoder that additionally incorporated laboratory measurements, chest radiographs, and their associated reports. To further investigate the incremental predictive value of chest imaging and radiology reports, we trained a third encoder: (3) Codes+Labs, which included coded events and laboratory measurements but excluded images and reports.

Diagnoses and procedures were extracted from hospital billing and procedure codes, prefixed by ICD version, and truncated to three-character categories to distinguish ICD-9 from ICD-10. Medications were extracted from prescription records and represented by normalized drug names, while ICU procedure events were represented by tokens indicating the occurrence of each procedure type. Laboratory measurements were mapped to 79 canonical variables, with values outside predefined variable-specific physiological ranges excluded. The remaining values for each variable were grouped into deciles, with each token identifying both the laboratory variable and its value bin. Chest radiographs and their associated reports were represented using frozen 1,152-dimensional image and text embeddings from MedSigLIP, computed for 227,835 studies from 65,379 patients. To limit vocabulary size, tokens occurring fewer than 25 times across the complete event stream were mapped to an unknown token. Each vocabulary also included 41 structural tokens representing special functions, demographic background, and time gaps.

## Sequence layout and context window

Each anchor-specific history was represented as a sequence with a fixed structure. The sequence began with a classification token and three demographic tokens representing recorded gender, age, and race. Each visit block contained a visit-start token, clinical events in chronological order, and a visit-end token. Time-gap tokens represented intervals between consecutive visit starts, and the sequence ended with an anchor token. Events not linked to a hospital admission were grouped by calendar day, with each day treated as an outpatient visit. Time gaps were represented by 16 discrete tokens following an artificial-time-token scheme: weekly categories for gaps shorter than 28 days, monthly categories for gaps up to one year, and a category for longer intervals. In addition to token identity, each position carried five contextual features: modality, encounter type, visit order, patient age at the event, and time from the event to the anchor. Image and report tokens in the Multimodal encoder additionally referenced their corresponding frozen embeddings (**Figure 2a**).

Each stored history was restricted to a limit of 4,096 tokens, with the truncation point adjusted to a visit boundary. For downstream prediction, the encoder processed the most recent eligible context of up to 512 tokens. When the initial context boundary fell within a visit, the start of the window was moved forward to the next visit boundary.

## Encoder architecture

Each discrete token was represented by a 256-dimensional concept embedding. Two continuous features: age at the event and time to the anchor were encoded using separate Time2Vec representations [26]. Each contained one linear and 15 periodic components, giving 16 dimensions per feature. The concept embedding and the two Time2Vec representations were concatenated into a 288-dimensional vector and projected to 256 dimensions through a linear layer followed by a GELU activation. Modality, encounter-type, and visit-order embeddings were then added, followed by layer normalization. For image and report tokens, the Multimodal encoder replaced the concept embedding with the corresponding frozen 1,152-dimensional MedSigLIP embedding projected to 256 dimensions by a learned linear layer. The resulting vector underwent the same subsequent embedding operations as other tokens (**Figure 2b**).

The backbone was a pre-layer-normalization Transformer encoder [27-29] with six layers, a hidden dimension of 256, eight attention heads of 32 dimensions each, a feed-forward intermediate dimension of 1,024, and dropout of 0.1. Rotary position embeddings were applied to token positions [30]. During pretraining, the masked-token head applied a linear layer, GELU activation, and layer normalization before a decoder whose output weights were tied to the concept-embedding matrix. Weights were initialized from a normal distribution with a standard deviation of 0.02. The patient-history vector concatenated the final hidden state at the anchor token with a mean-pooled representation of the sequence's final hidden states. Each component had 256 dimensions, producing a 512-dimensional history vector. Pooling had no learned parameters. The Codes-only and Multimodal encoders contained approximately 6.3 and 7.1 million parameters, respectively (**Supplementary Figure 1**).

**a)**

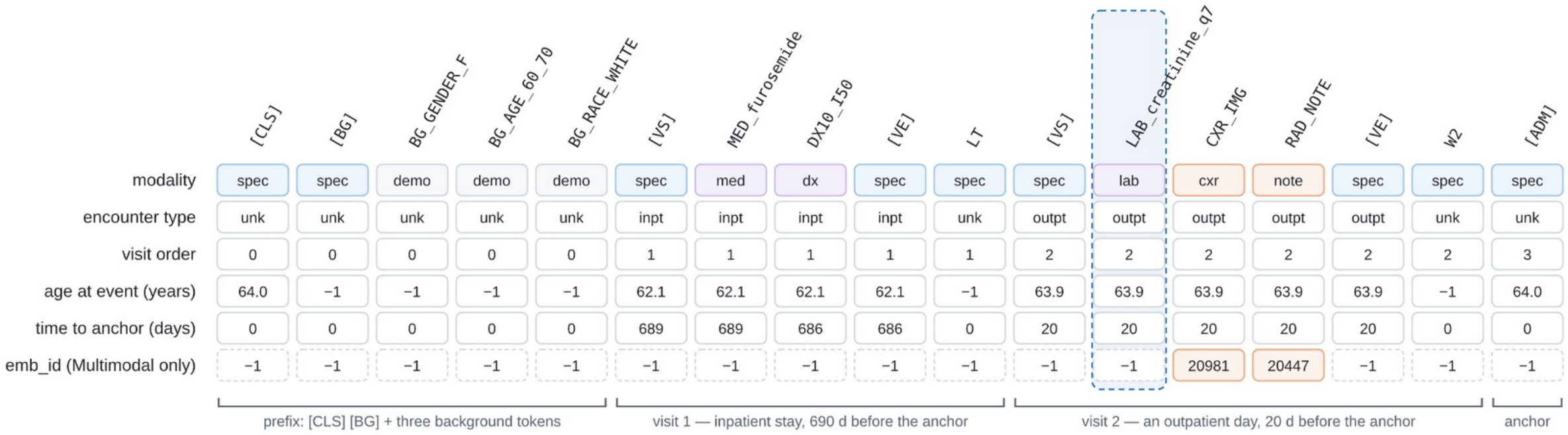

**b)**

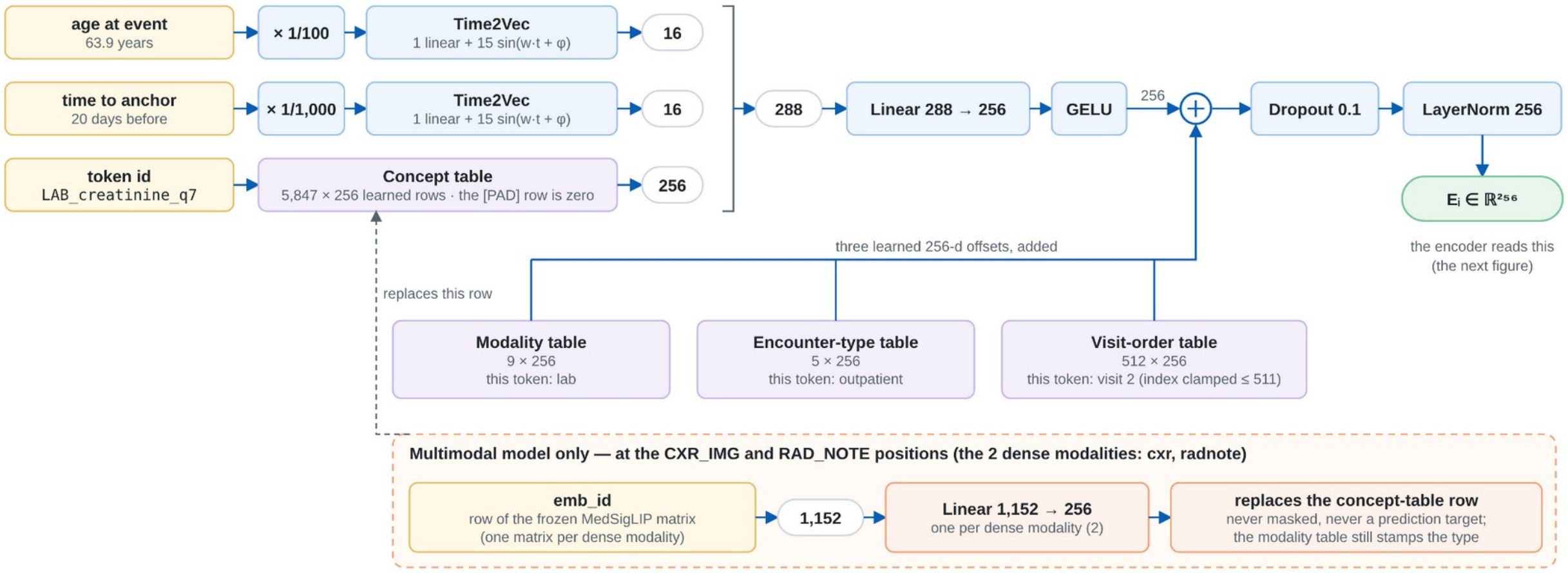

**Figure 2 | The sequence as the encoder receives it, and the event embedding of one token.**

a) One history exactly as the encoders read (an illustrative patient of seventeen positions) with the six aligned channels every token carries: concept id, modality, encounter type, visit order, age at the event and time to the anchor, with sentinel values on the structural tokens and, read by the Multimodal encoder only, the pointer to a frozen embedding on an image or report token. The highlighted column is the token panel b follows. b) How that position becomes the 256-dimensional vector the transformer reads, drawn from the Multimodal encoder’s configuration and its instantiated modules, so that every printed number is the model’s own. The concept embedding ($5,847 \times 256$) is concatenated with two Time2Vec encodings of the two continuous channels, each one linear and 15 periodic components, into a 288-wide vector, projected back to 256 through a linear layer with a GELU activation, and the modality, encounter-type and visit-order embeddings are added before layer normalisation. An image or report token takes the dense path instead: its frozen 1,152-dimensional MedSigLIP embedding is projected to 256 by a learned linear layer and replaces the concept embedding at that position.

## Self-supervised pretraining

Each encoder was pretrained using a masked-token prediction objective on eligible concept-token positions [28]. For each sequence, 20% of these positions were selected for prediction, 80% of the selected tokens were replaced by a mask token, 10% by a random token, and 10% were left unchanged. Image and report tokens were not masked. The pretraining corpus combined sequences from hospital-admission, ICU-admission, and hospital-discharge anchors for patients in the training split. The common patient partition prevented patients from contributing sequences to both the model-fitting and held-out splits. A sequence was eligible for pretraining only when it contained at least one maskable concept token. Histories longer than the 512-token context window contributed up to eight windows, with boundaries adjusted to visit boundaries. This allowed pretraining to use more of a stored history than the single recent-context window used for downstream prediction.

Models were optimized using AdamW [31] with a learning rate of $5 \times 10^{-5}$ and weight decay of 0.01. The learning rate increased linearly over the first 10% of optimization steps and then decayed linearly. Gradients were clipped to a maximum norm of 1.0. Training used a batch size of 64. Models were trained for up to 50 epochs, with early stopping based on validation loss and a patience of 10 epochs. The checkpoint with the lowest validation loss was retained. Pretraining was performed on a single NVIDIA RTX 4090 GPU.

## Reference models

For each outcome, the reference model was a logistic regression using reference variables available at the corresponding anchor. At hospital admission, these reference variables were age, gender, race, insurance status, marital status, admission type, and arrival through the emergency department. At ICU admission, the reference additionally included the ICU care unit and the elapsed time from hospital admission to ICU entry. At hospital discharge, the reference additionally included hospital length of stay and discharge disposition.

## Use of the history representation

We evaluated four settings: a frozen probe, an add-on model, outcome-specific fine-tuning, and multitask fine-tuning (**Figure 1b**). (1) In the frozen-probe setting, the encoder was kept fixed, and its 512-dimensional history vector was used as the sole input to a logistic regression model. (2) In the add-on setting, logistic regression was applied to the history vector concatenated with the anchor-specific reference variables. (3) In outcome-specific fine-tuning, a separate Multimodal encoder with a linear classification head was optimized end to end for each outcome. (4) In multitask fine-tuning, one model per anchor shared the Multimodal encoder across outcomes. A learned task token appended after the anchor token identified the target outcome and its corresponding output in a shared linear head. Each batch contained examples from a single outcome, and the number of optimizer steps per epoch equaled the sum of the corresponding outcome-specific training steps. Both fine-tuning settings used binary cross-entropy with the positive class weighted by the negative-to-positive sample ratio, a learning rate of $2 \times 10^{-5}$, a batch size of 32, and up to 20 epochs. The optimizer, learning-rate schedule, and gradient clipping followed the pretraining setup. Early stopping used a patience of five epochs, based on area under the precision-recall curve (AUPRC) over validation data for outcome-specific models and unweighted mean validation AUPRC across outcomes for multitask models.

## Evaluation and statistical analysis

Patients were randomly assigned to training, validation, and test sets in proportions of 75%, 10%, and 15%, respectively, with all admissions from the same patient restricted to a single split. The same patient-level partition was used across all prediction anchors and for both self-supervised pretraining and downstream evaluation. Models were fitted on the training split, selected using the validation split, and evaluated on the held-out test split. AUPRC was the primary discrimination metric, with area under the receiver operating characteristic curve (AUROC) reported alongside it. We calculated 95% confidence intervals using a non-parametric percentile bootstrap [32]. Within the full test population and each stratum, prediction anchors were resampled with replacement 1,000 times using a fixed random seed. AUPRC and AUROC were recalculated for each resample. Resamples containing only one outcome class were discarded. The 2.5th and 97.5th percentiles of the resulting distributions formed the 95% confidence intervals. For comparisons between models, the same bootstrap resamples were used for both models, and confidence intervals were calculated from the resulting distribution of paired performance differences.

Each experiment was evaluated in the full eligible test population and in prespecified strata describing the available history. History strata distinguished anchors with and without an earlier hospital admission. Imaging strata distinguished anchors with and without prior chest imaging in the stored history and, among those with imaging, whether at least one image or report token remained within the 512-token encoder context.

## Representation analyses

We analyzed the Multimodal encoder's learned concept-embedding table. The table contained 5,847 rows of 256 dimensions. Rows were L2-normalized, and similarity between embeddings was measured using cosine similarity. Low-dimensional maps were generated using t-distributed stochastic neighbor embedding (t-SNE) [33]. These maps and embedding-similarity matrices were descriptive and were not used as stand-alone evidence of clinical structure.

# 3 Results

## Cohort characteristics

We included all 546,028 hospital admissions from 223,452 patients, with a median of 1 and a mean of 2.44 admissions per patient. The median age at admission was 61 years, and 52.0% of admissions were among female patients (**Supplementary Table 1; Supplementary Figure 2**). Outcome prevalence varied across the eligible populations. In-hospital mortality occurred in 2.16% of all hospital admissions, whereas any mechanical ventilation occurred in 44.92% of the 83,090 eligible admissions that included an ICU stay. Outcome-specific prevalences and eligible populations are provided in **Supplementary Table 2**.

## Longitudinal record and context-window coverage

At hospital admission, 59.1% of admissions had at least one earlier hospital admission, whereas 40.9% had none in the available inpatient record. An eligible prior chest radiograph was present in the history for 26.8% of admissions. The longitudinal event stream contained 160,822,999 events, of which 82.1% were laboratory measurements. The resulting vocabularies contained 5,121 tokens for Codes-only and 5,847 for the Multimodal models (**Supplementary Figure 3**). The pretraining corpus contained 701,638 sequences for Codes-only and 852,095 sequences for the Multimodal encoders. At hospital admission, the median stored history contained 33 tokens for Codes-only and 184 for Multimodal. Stored histories exceeded the 512-token encoder context window for 5.1% of Codes-only sequences and 30.0% of Multimodal sequences. The same pattern was observed at ICU admission and hospital discharge, where a larger proportion of Multimodal histories than Codes-only histories exceeded the context window (**Supplementary Figure 4**).

## Evaluation population and prespecified strata

The patient-level partition yielded 167,589 patients and 408,693 admissions in the training set, 22,345 patients and 54,530 admissions in the validation set, and 33,518 patients and 82,805 admissions in the test set. The test set included 14,294 ICU stays. At hospital discharge, 81,018 observations were eligible for 30-day readmission and 30-day mortality. At hospital admission, 49,287 test admissions had at least one earlier hospital admission and 33,518 had none. Prior chest imaging was available in the stored history for 22,464 test admissions, of which 18,027 retained at least one image or report token within the encoder's context window.

## Multimodal pretraining yielded higher performance than Codes-only pretraining

We examined whether richer longitudinal representations provided additional predictive value beyond representations learned from coded data alone. We compared add-on models that combined the same anchor-specific reference variables with either the frozen Codes-only or Multimodal history vector. At the hospital admission decision point, the mean AUROC and AUPRC across the ten outcomes for the Codes-only encoder were 0.731 and 0.410, respectively. For the Multimodal encoder, these were 0.795 and 0.509, respectively (**Figure 3a**). At the ICU admission decision point, the mean AUROC and AUPRC across the nine outcomes for the Codes-only encoder were 0.754 and 0.469, respectively. For the Multimodal encoder, these were 0.817 and 0.552, respectively (**Figure 3b**). At the hospital discharge decision point, the mean AUROC and AUPRC across the two outcomes for the Codes-only encoder were 0.831 and 0.443, respectively. For the Multimodal encoder, these were 0.837 and 0.459, respectively (**Figure 3c**). Across all 21 prediction tasks, adding the frozen Multimodal history vector to the corresponding reference model increased both AUROC and AUPRC (**Supplementary Tables 3–4**).

**a)**

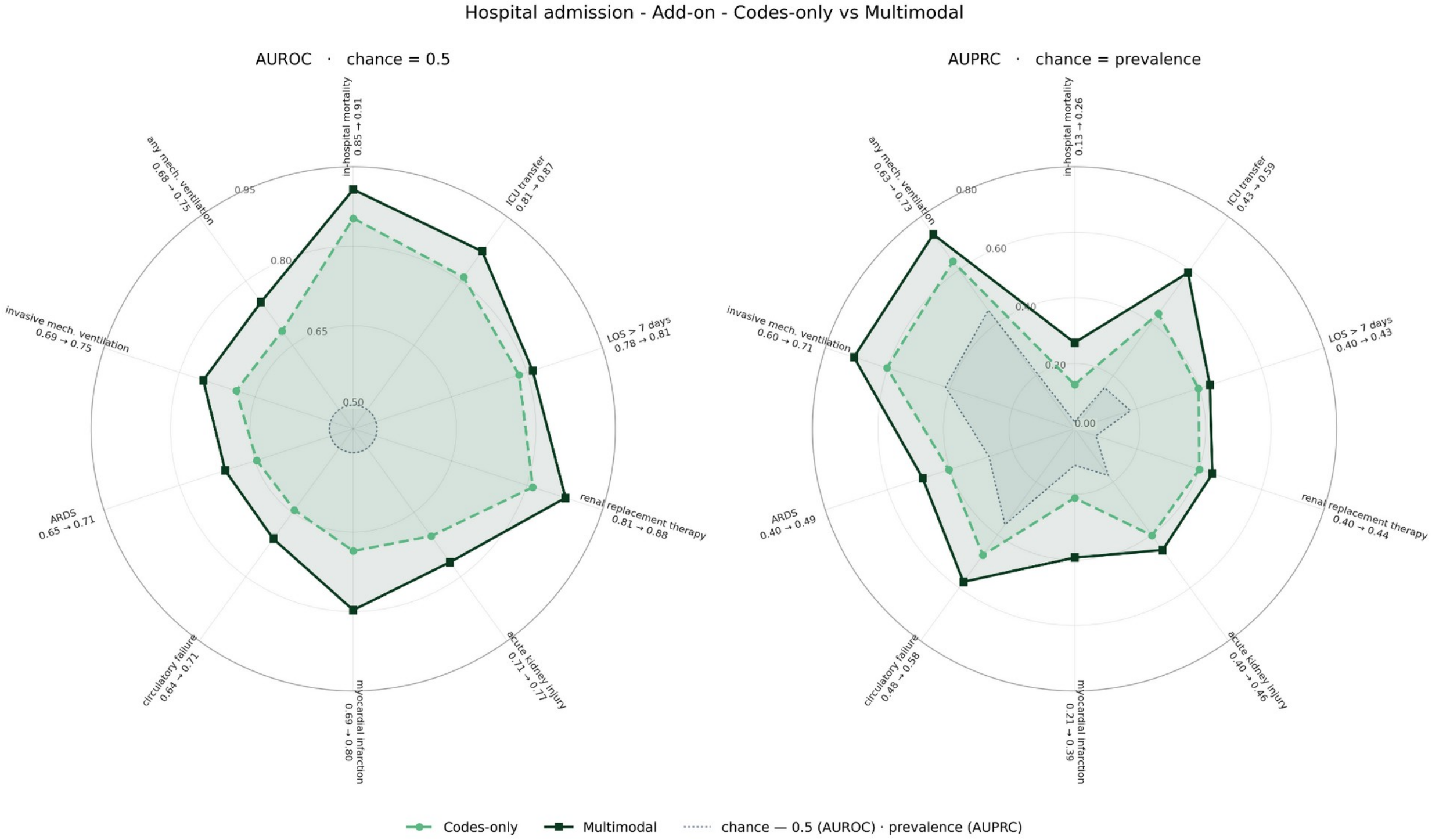

**b)**

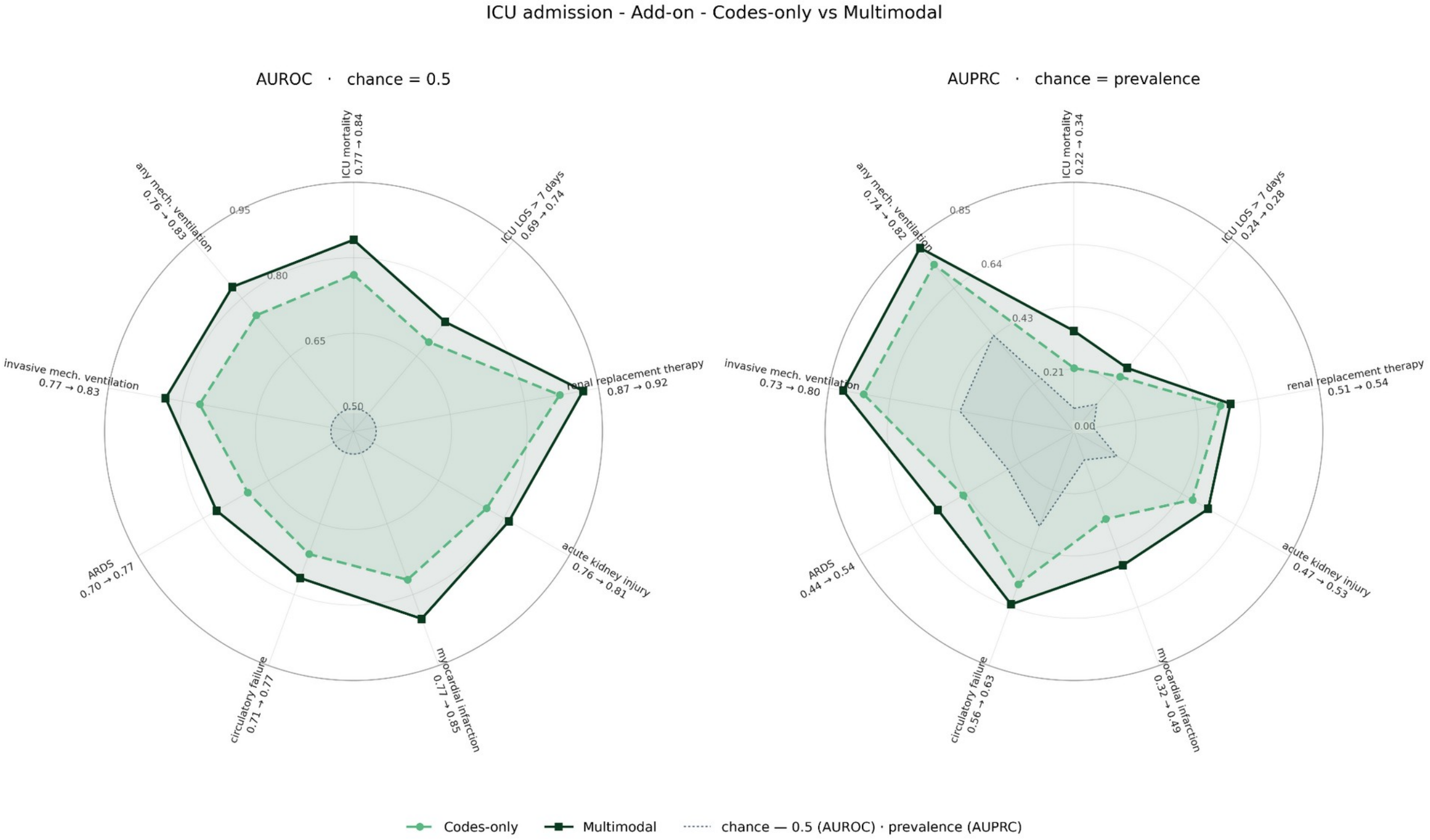

Figure 3 (continued on next page)

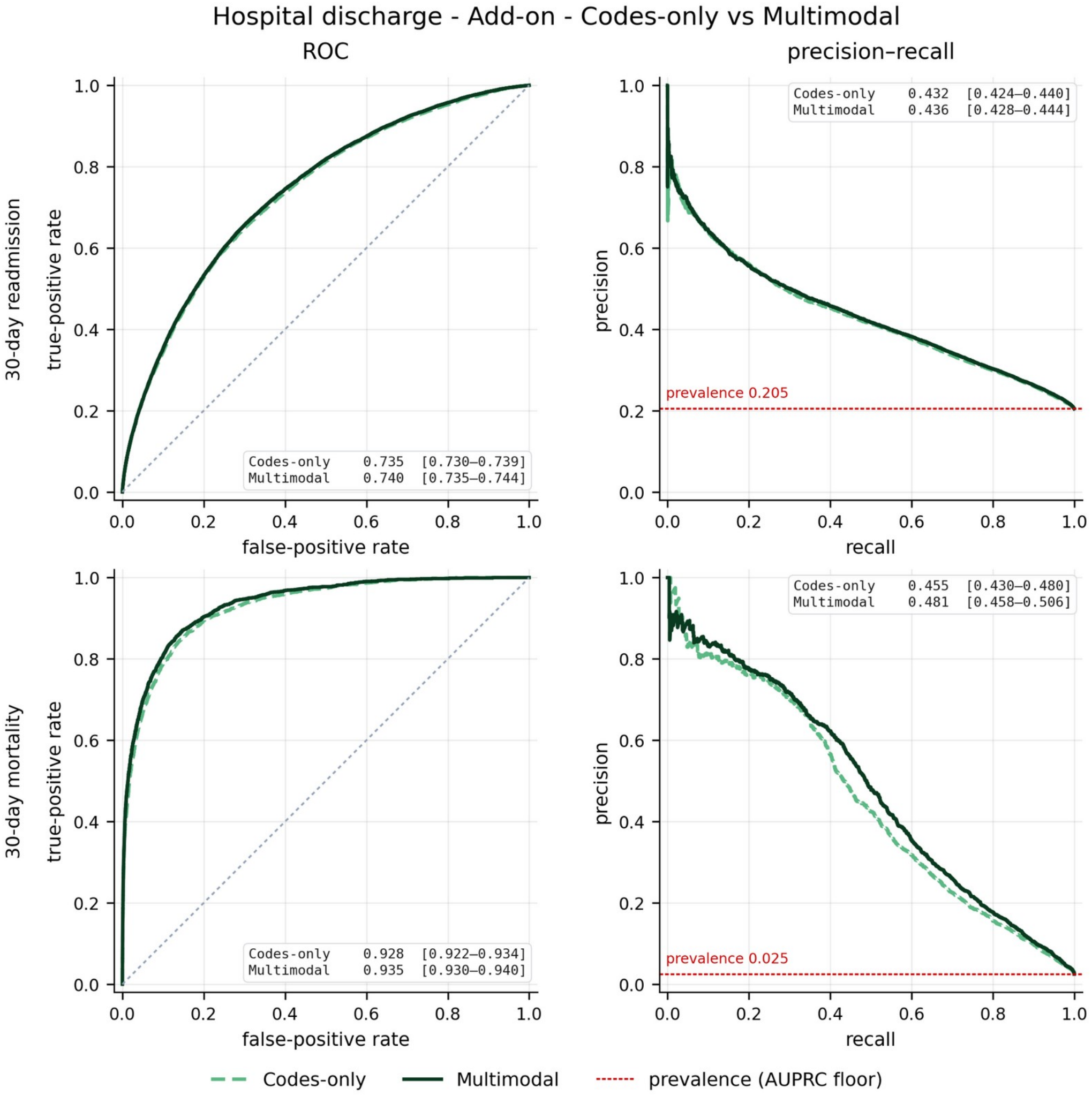

**c)**

**Figure 3 | Multimodal versus Codes-only pretraining across hospital admission, ICU admission, and hospital discharge.**

Performance on the held-out test set for add-on models combining the anchor-specific reference baseline model with either the frozen Codes-only history vector or the frozen Multimodal history vector. AUROC is shown on the left and AUPRC on the right. For AUROC, chance performance is 0.5 and for AUPRC, chance performance corresponds to outcome prevalence.

a) Hospital admission. Radar plots across the ten evaluated outcomes. Mean AUPRC was 0.410 with Codes-only and 0.509 with Multimodal. Mean AUROC was 0.731 and 0.795, respectively. The Multimodal polygon lay outside the Codes-only polygon on every spoke in both metrics. b) ICU admission. Radar plots across the nine evaluated outcomes. Mean AUPRC was 0.469 with Codes-only and 0.552 with Multimodal. Mean AUROC was 0.754 and 0.817, respectively. The Multimodal polygon again lay outside the Codes-only polygon on every spoke. c) Hospital discharge. Receiver operating characteristic and precision–recall curves for the two discharge outcomes. For 30-day post-discharge mortality, AUPRC was 0.455 with Codes-only and 0.481 with Multimodal, and AUROC was 0.928 and 0.935, respectively. For 30-day readmission, AUPRC was 0.432 and 0.436, and AUROC was 0.735 and 0.740. The prevalence of each outcome is shown as a dotted horizontal line in the precision–recall plots.

## Incremental gains with increasingly rich patient histories among patients with imaging in context

To examine the incremental value of laboratory measurements and chest imaging, we compared Codes-only, Codes+Labs, and Multimodal among patients whose prior imaging was retained within the 512-token context window. We decomposed the gains into three components: the improvement of Codes-only over the reference model, the additional gain from Codes-only to Codes+Labs, and the additional gain from Codes+Labs to Multimodal. At the hospital admission decision point, the mean add-on AUROC improvement increased from +0.079 with Codes-only to +0.136 with Codes+Labs and +0.159 with Multimodal (**Figure 4**). At the ICU admission decision point, the corresponding mean AUROC improvements were +0.073, +0.148, and +0.161, respectively. At the hospital discharge decision point, the improvements were +0.097, +0.106, and +0.106, respectively (**Supplementary Figure 5**).

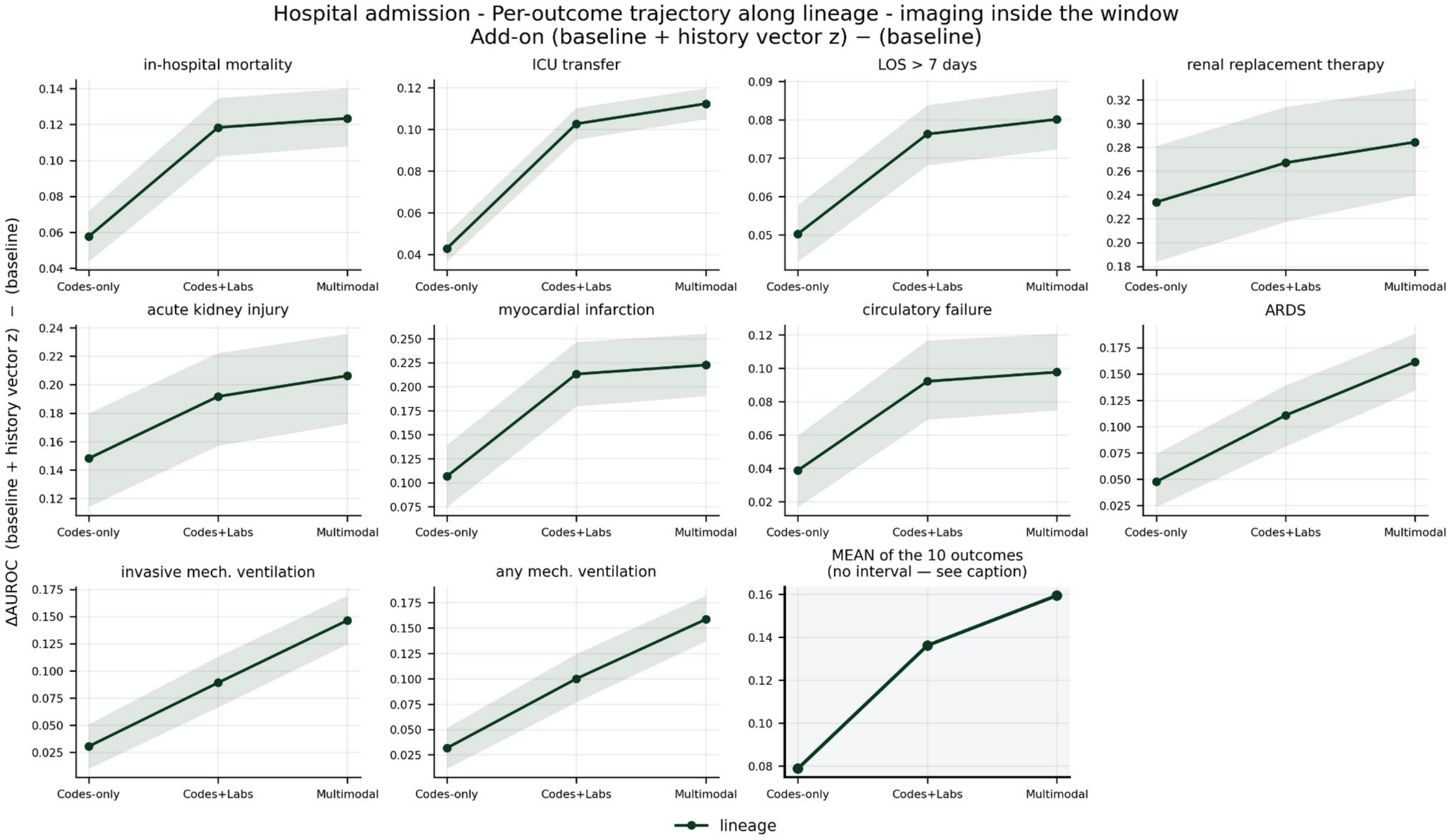

**Figure 4 | Outcome-specific AUROC gains with increasingly rich history among hospital-admission patients with imaging in context.**

Add-on change in AUROC on the held-out test set among patients with prior chest imaging retained within the 512-token encoder context. Performance is shown for Codes-only, Codes+Labs, and Multimodal relative to the hospital-admission reference model, with one panel for each of the ten evaluated outcomes. Lines connect the three encoder configurations. Shaded intervals show the 95% bootstrap confidence interval for each encoder's add-on improvement relative to the reference model, based on 1,000 paired resamples. These intervals do not test the pairwise difference between adjacent encoder variants. The final panel shows the mean across outcomes. The mean add-on improvement increased from +0.079 with Codes-only to +0.136 with Codes+Labs and +0.159 with Multimodal. The observed increase from Codes-only to Codes+Labs was larger than the subsequent Multimodal increment for each outcome. For myocardial infarction, the gain increased from +0.107 to +0.213 after laboratory history was added. The largest additional changes with Multimodal were observed for any mechanical ventilation (+0.059), invasive mechanical ventilation (+0.058), and ARDS (+0.051).

## Fine-tuning improved the pretrained representation for most outcomes

We next evaluated whether updating the pretrained Multimodal encoder for each outcome improved performance beyond using its frozen representation. Because the fine-tuned models received the patient sequence alone, we compared them directly with the frozen-probe models, which used the same pretrained representation without updating the encoder. Fine-tuning improved AUROC for most outcomes across all three prediction anchors (**Figure 5**). The mean paired improvement over the frozen probe was +0.021 at hospital admission, +0.023 at ICU admission, and +0.019 at hospital discharge. AUPRC showed the same overall pattern, with mean paired improvements of +0.040 at hospital admission, +0.050 at ICU admission, and +0.072 at hospital discharge (**Supplementary Figure 6**).

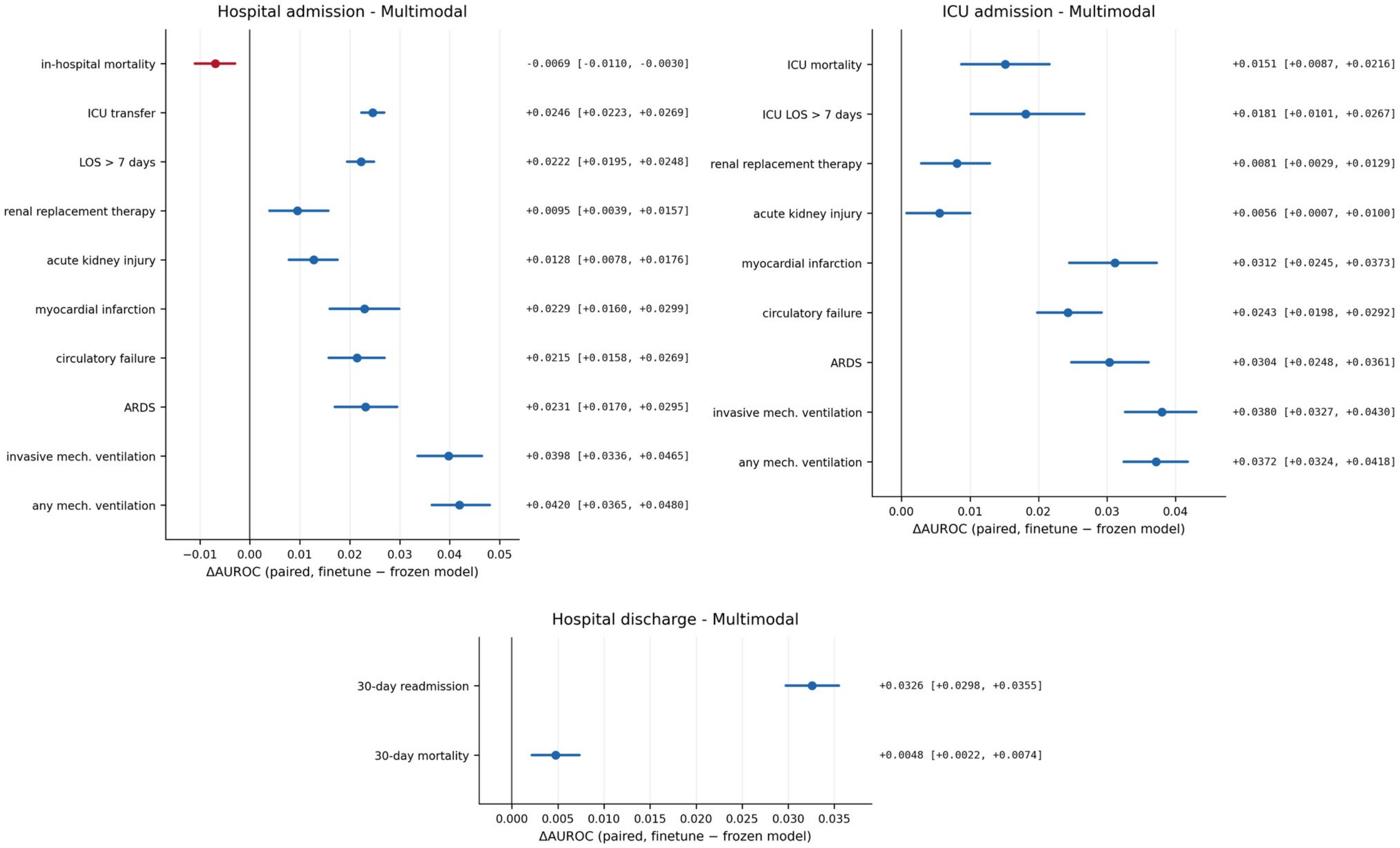

**Figure 5 | AUROC difference between outcome-specific fine-tuning and the frozen Multimodal probe across three prediction anchors.**

Paired differences in AUROC on the held-out test set between the Multimodal encoder fine-tuned end to end for each outcome and the corresponding frozen Multimodal representation evaluated using a linear probe. Positive values favor fine-tuning and negative values favor the frozen probe. Error bars show 95% confidence intervals from 1,000 paired bootstrap resamples using the same resample indices for both models. Mean paired improvements were +0.021 at hospital admission, +0.023 at ICU admission, and +0.019 at hospital discharge. In-hospital mortality at hospital admission was the only outcome for which the interval favored the frozen probe, with a paired difference of −0.007 (95% CI, −0.0110 to −0.0030).

## Multitask fine-tuning did not improve over outcome-specific models

We also assessed whether one multitask model at each prediction anchor could replace separately fine-tuned outcome-specific models. We compared one Multimodal model trained separately for each of the 21 outcomes with one multitask Multimodal model per anchor that shared the encoder across outcomes. In AUROC, multitask performance was close to outcome-specific performance but showed no clear advantage for any outcome (**Figure 6**). The mean paired difference, calculated as multitask minus outcome-specific performance, was −0.005 at hospital admission, −0.005 at ICU admission, and −0.0002 at hospital discharge. Differences were larger in AUPRC (**Supplementary Figure 7**). The mean paired difference was −0.009 at hospital admission, −0.014 at ICU admission, +0.002 at hospital discharge. **Supplementary Tables 3–4** compare the five approaches across outcomes in AUROC and AUPRC for Multimodal models.

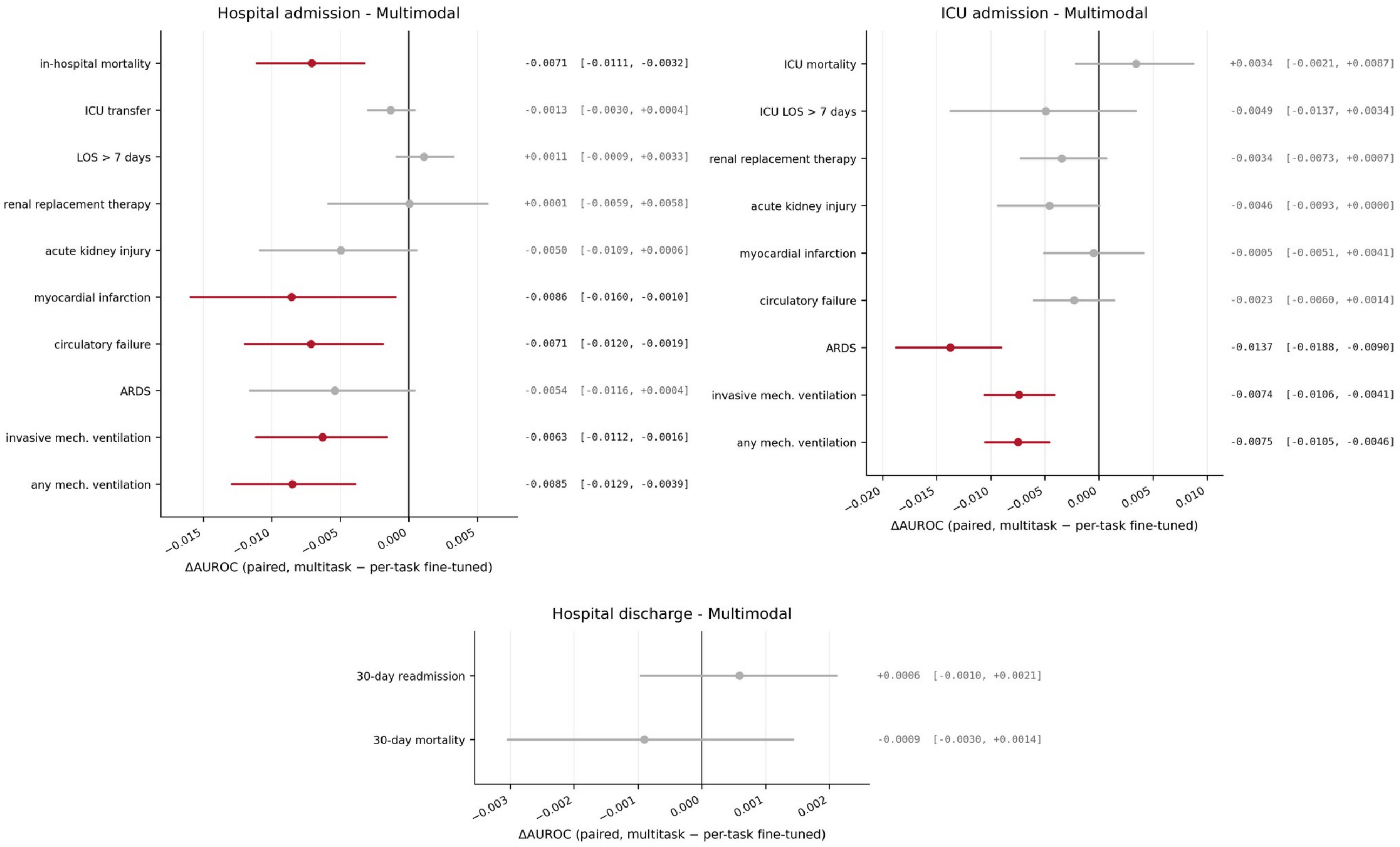

**Figure 6 | AUROC difference between multitask and outcome-specific fine-tuning across three prediction anchors.**

Paired differences in AUROC on the held-out test set between one Multimodal multitask model per prediction anchor and separately fine-tuned Multimodal models for each outcome. Differences are calculated as multitask minus outcome-specific performance. Positive values favor multitask fine-tuning and negative values favor outcome-specific fine-tuning. Error bars show 95% confidence intervals from 1,000 paired bootstrap resamples using the same resample indices for both models. Mean paired differences were −0.005 at hospital admission, −0.005 at ICU admission, and −0.0002 at hospital discharge. Five hospital-admission outcomes and three ICU-admission outcomes had intervals excluding zero, all in favor of outcome-specific fine-tuning, neither discharge outcome showed a clear difference.

## The learned concept space reflected record-type structure

We next examined whether the learned embedding space of the Multimodal encoder, with one 256-dimensional vector per vocabulary token, reflected structure within and across clinical record types. The mean cosine similarity across randomly paired concept tokens was 0.14, while mean within-type similarity ranged from 0.10 for laboratory tokens to 0.32 for ICU procedure events (**Supplementary Figure 8a**). A t-SNE projection of 5,804 clinical concept tokens illustrated this organization, with different record types occupying distinct regions of the projected space (**Supplementary Figure 8b**).

## Diagnosis structure and laboratory value order emerged in the learned space

We next examined whether the learned concept space captured finer structure within diagnoses and laboratory measurements. Diagnosis embeddings were organized by ICD chapter, with ICD-9 and ICD-10 codes forming adjacent but distinguishable subclusters within many chapters (**Figure 7a**). Despite the absence of explicit cross-version mapping during pretraining, corresponding diagnoses were positioned close to one another in the learned space. Similarly, although no explicit information about laboratory bin ordering was provided, decile embeddings from the same analyte often followed ordered trajectories from lower to higher values (**Figure 7b**). These findings indicate that the learned concept space captured both diagnostic relationships across coding systems and the ordinal structure of laboratory measurements.

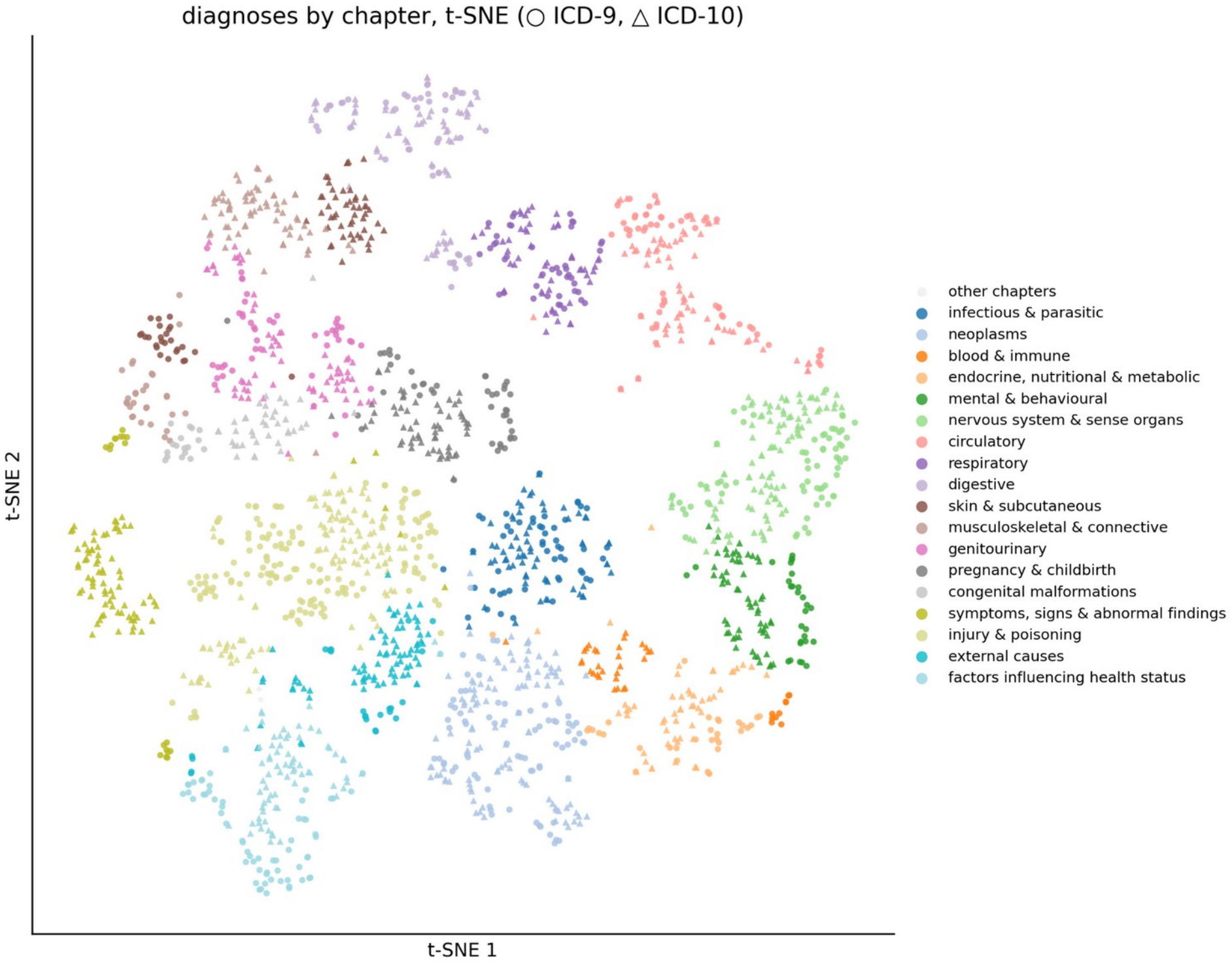

**a)**

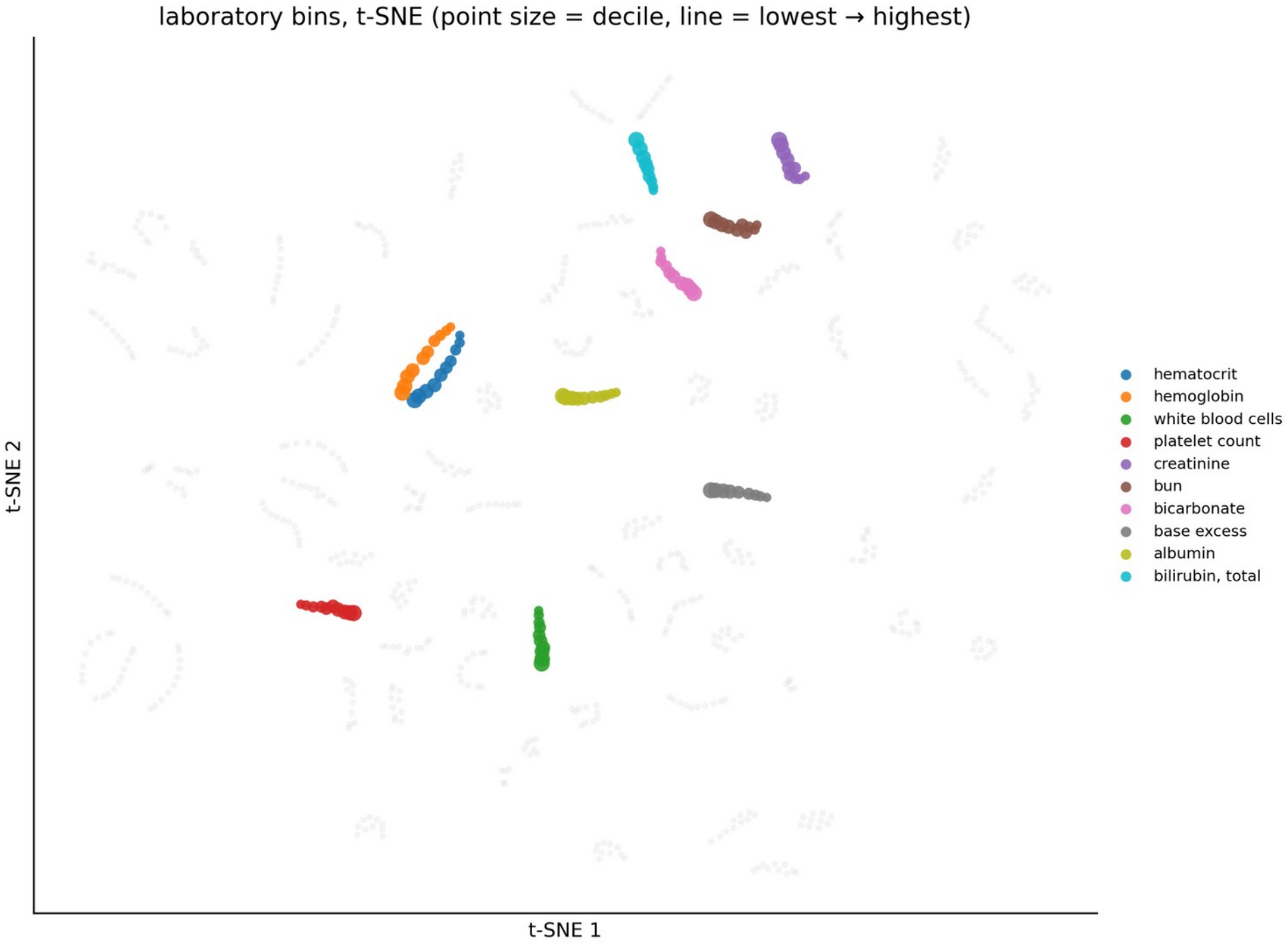

**b)**

**Figure 7 | Diagnosis structure across coding systems and ordinal organization of laboratory values.**

Concept embeddings from the Multimodal encoder were analyzed in the original 256-dimensional space using cosine similarity and visualized using t-SNE.

a) Diagnosis embeddings. t-SNE projection of the 2,071 diagnosis tokens, colored by harmonized ICD chapter and shaped by coding system (824 ICD-9 tokens shown as circles and 1,247 ICD-10 tokens as triangles). The 18 chapters containing at least 25 diagnosis tokens are labeled. Diagnosis chapters occupy distinct regions of the projection, while ICD-9 and ICD-10 tokens form adjacent subclusters within many chapters. b) Laboratory embeddings. t-SNE projection of the 724 laboratory tokens. Ten representative analytes are highlighted for visualization, with their value-bin embeddings connected in increasing value order and marker size increasing with bin rank. Other laboratory tokens are shown in gray. The visualization illustrates the ordered trajectories formed by laboratory-value embeddings.

### Visit order and categorical context were encoded differently

Beyond concept embeddings, the encoder learned additional embeddings for visit order, modality, and encounter type during pretraining (**Supplementary Figure 9**). Mean cosine similarity between visit-order embeddings was 0.79 at a gap of one visit and generally declined to 0.69 at a gap of 39 visits. The categorical embeddings showed different patterns: the nine modality embeddings had a mean off-diagonal cosine similarity of −0.02, whereas the five encounter-type embeddings were more similar, with a mean of 0.38.

## 4 Discussion

This study demonstrates the value of self-supervised learning from longitudinal patient records for clinical prediction at hospital admission, ICU admission, and hospital discharge. Representations learned from multimodal patient histories, including coded events, laboratory measurements, chest radiographs, and their associated reports, provided greater predictive value than representations learned from coded histories alone. Although the downstream prediction models were trained using outcome-specific labels, the encoder was pretrained without these labels and could be reused across prediction tasks without further adaptation in the frozen setting. These findings suggest that a common pretrained encoder can generate informative patient representations across different clinical decision points, despite differences in the amount and type of information available at each point. This supports an approach in which patient representations are updated as new clinical information becomes available and reused across multiple prediction tasks.

The additional predictive value of multimodal histories varied across decision points. Differences between Codes-only and Multimodal were larger at hospital and ICU admission and smaller at hospital discharge. At discharge, the eligible patient history included the entire index hospitalization, while the reference model already accounted for length of stay and discharge disposition. Most of the observed improvement at discharge was achieved with Codes-only, with smaller gains from adding laboratory measurements and imaging. This pattern may reflect greater overlap between the information captured by the learned representation and the reference variables available at discharge.

Among patients with prior imaging retained within the context window, laboratory measurements provided a larger additional improvement than chest imaging at hospital and ICU admission. The incremental benefit of chest radiographs and their associated reports varied across outcomes, with the largest AUROC gains observed for mechanical ventilation and ARDS. At hospital discharge, adding imaging produced little change in mean AUROC. These findings suggest that the predictive value of additional modalities varies across outcomes and clinical decision points.

The comparison between frozen and fine-tuned representations highlights a trade-off between predictive performance and reusability. Frozen representations are reusable: one pretrained encoder can produce vectors for several outcomes, and these vectors can be added to relatively simple downstream models. Outcome-specific fine-tuning improved AUPRC for 20 of the 21 outcomes and improved mean AUROC at all three anchors, showing that the frozen representation was not the upper limit of performance. Hospital-admission mortality was the exception: its AUPRC difference was inconclusive, and its AUROC favored the frozen probe. Fine-tuning therefore provided additional predictive benefit for most tasks, but at the cost of outcome-specific training and reduced reuse.

Multitask fine-tuning offered a different compromise. Replacing 21 outcome-specific models with 3 anchor-specific multitask models greatly reduced the number of models that would need to be trained and maintained. However, multitask learning did not show a clear performance improvement for any displayed outcome, and several hospital-admission and ICU-admission outcomes favored outcome-specific models, particularly in AUPRC. The mean losses were modest, and many individual confidence intervals included zero, so the findings do not imply that multitask learning is unsuitable. Instead, they define an operational trade-off between model consolidation and predictive performance. Whether that trade-off is acceptable would depend on local computing resources and the clinical importance of small performance differences for individual outcomes.

The representation analyses suggest that pretraining captured clinically relevant structure. Diagnosis embeddings showed organization by ICD chapter, with related ICD-9 and ICD-10 categories positioned close to one another despite the absence of explicit cross-version mapping supervision. Laboratory embeddings also showed patterns consistent with the ordering of laboratory values. These findings suggest that clinical relationships can emerge through self-supervised learning from patient histories. However, the t-SNE maps are descriptive and should not be interpreted as quantitative evidence of clinical relationships on their own.

Several design features strengthen this study. Using the same Transformer backbone and pretraining procedure across input configurations enabled consistent comparisons between encoders. The same patient-level partition was used for pretraining and downstream evaluation, preventing admissions from the same patient from crossing data splits. Anchor-specific temporal eligibility rules restricted the input to information available at each prediction point. Comparisons across encoders used the same reference models, and paired bootstrap resampling accounted for the dependence between model predictions when estimating performance differences. Finally, evaluating the learned representations at three clinically distinct decision points allowed us to examine their predictive utility across different stages of hospitalization.

The study has several limitations. First, all data came from a single medical center, and the encoders were not evaluated at another hospital, in a later time period, or in a prospective clinical workflow. The findings demonstrate predictive utility across outcomes and prediction anchors within the study cohort, but external generalizability remains untested. Second, the available patient history was incomplete: 40.9% of admissions had no earlier inpatient admission in the database, and care received outside the health system was not observed. Outpatient history was captured mainly through laboratory measurements and imaging. These limitations may affect the amount of information available to the encoder and the predictive value of the learned representations. Third, chest radiographs and their associated reports were represented using frozen embeddings from an external medical vision–language model. We did not use an imaging-specific pretraining objective or jointly optimize the image and report representations with the longitudinal encoder. Fourth, the sequential modality analysis did not isolate the effects of individual modalities, as adding modalities changed sequence lengths, eligible pretraining windows, and learned model parameters. Finally, as with any retrospective EHR study, outcome definitions, timestamp quality, and incomplete documentation may introduce errors in patient histories and outcome labels.

Future studies should evaluate the learned representations across multiple health systems and prospectively assess their clinical utility when combined with more comprehensive prediction models. Multimodal pretraining could be extended to include clinical notes, additional imaging modalities, and modality-specific self-supervised objectives. Beyond predictive performance, future evaluations should examine clinical decision thresholds, subgroup performance, integration into clinical workflows, and whether the predictions lead to better clinical decisions and patient outcomes.

# 5 Conclusion

Self-supervised pretraining transformed longitudinal hospital records into reusable patient-history representations that provided incremental predictive value at hospital admission, ICU admission, and hospital discharge. Multimodal histories provided greater predictive value than coded histories alone, particularly at hospital and ICU admission. Among patients with imaging in context, laboratory measurements provided substantial additional gains, while the incremental benefit of chest imaging varied across outcomes and prediction points. Outcome-specific fine-tuning improved most tasks, whereas multitask learning reduced the number of models at a modest performance cost. The learned embeddings also reflected clinically relevant structure across diagnosis systems, laboratory values, record types, and visit context. These findings support longitudinal representation learning as a flexible approach for reusing patient information across clinical prediction tasks, although external and prospective validation remains necessary before clinical deployment.

# Declarations

**Acknowledgements:** none

**Funding Statement:** This study is funded by the National Institutes of Health 1OT2OD037995-01

**Conflicts of Interest:** Dr. Gabriel’s institution, the University of California, has received funding and/or product for research from Wellcome Leap (Los Angeles, CA), Advanced Research Projects Agency for Health (Bethesda, MD), National Institutes of Health (Bethesda, MD), Anesthesia Patient Safety Foundation (Schaumburg, Illinois), Avanos Medical (Alpharetta, GA), Pacira Biosciences (Tampa, FL), Takeda (San Diego, CA), and Merck (Rahway, NJ).

**Classification:** Artificial Intelligence, critical care medicine, predictive modeling

# Supplementary Figure 1

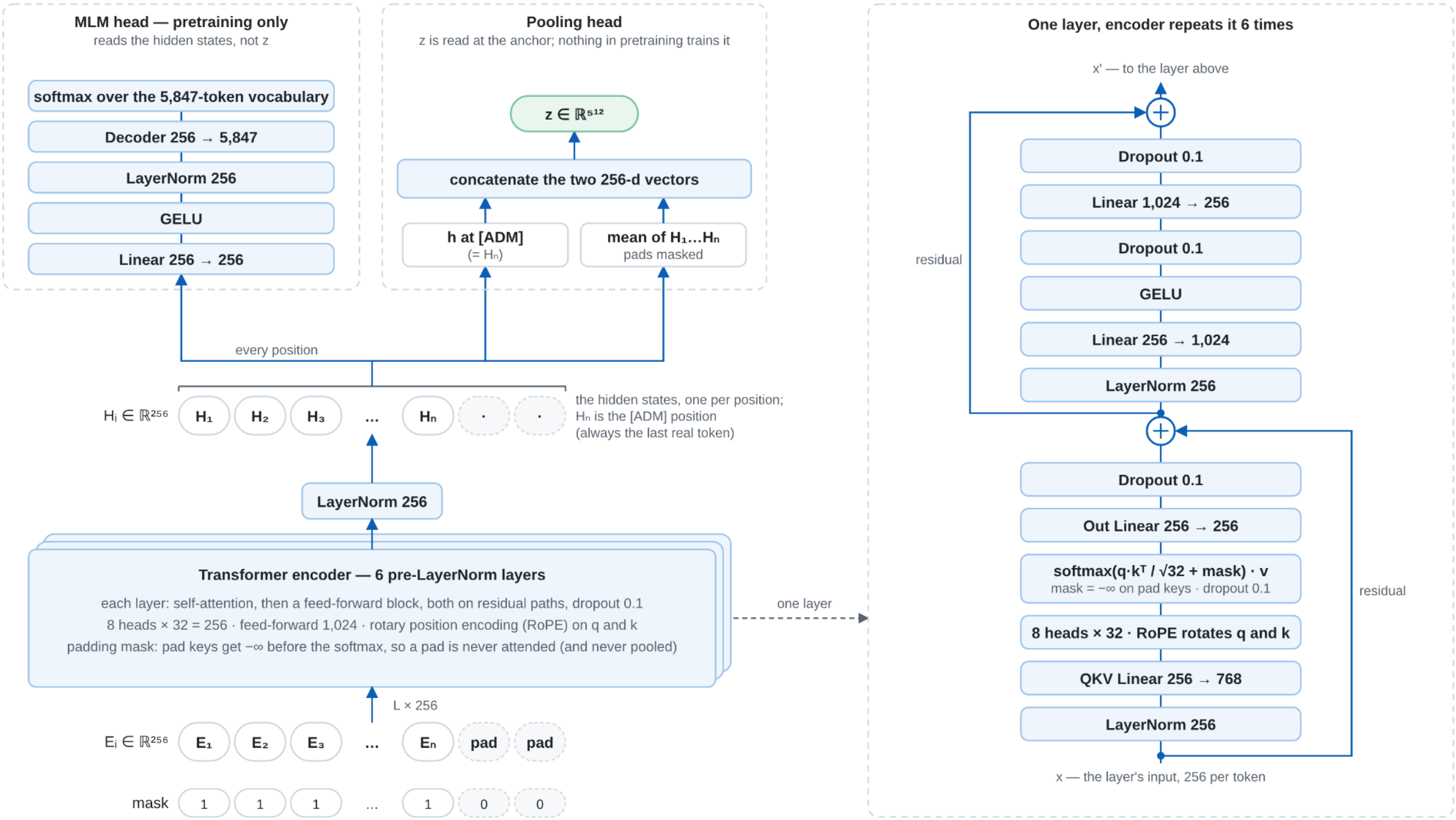

**Supplementary Figure 1 | The encoder, one of its layers, and two readers of its hidden states.** The backbone of every encoder: six pre-layer-normalization transformer layers, each with eight attention heads of 32 dimensions under rotary position embeddings on the token index, a feed-forward block of 256 → 1,024 → 256 with residual connections, and dropout 0.1. Two readers take the final hidden states. During pretraining, the masked-token head (a linear layer, a GELU and a layer normalization, then a decoder tied to the concept-embedding matrix) predicts the 20 % of concept positions selected per sequence, of which 80 % were masked, 10 % replaced and 10 % left unchanged. Downstream, the pooling concatenates the hidden state at the anchor token with the mean over all real tokens into the 512-dimensional history vector.

# Supplementary Figure 2

## a)

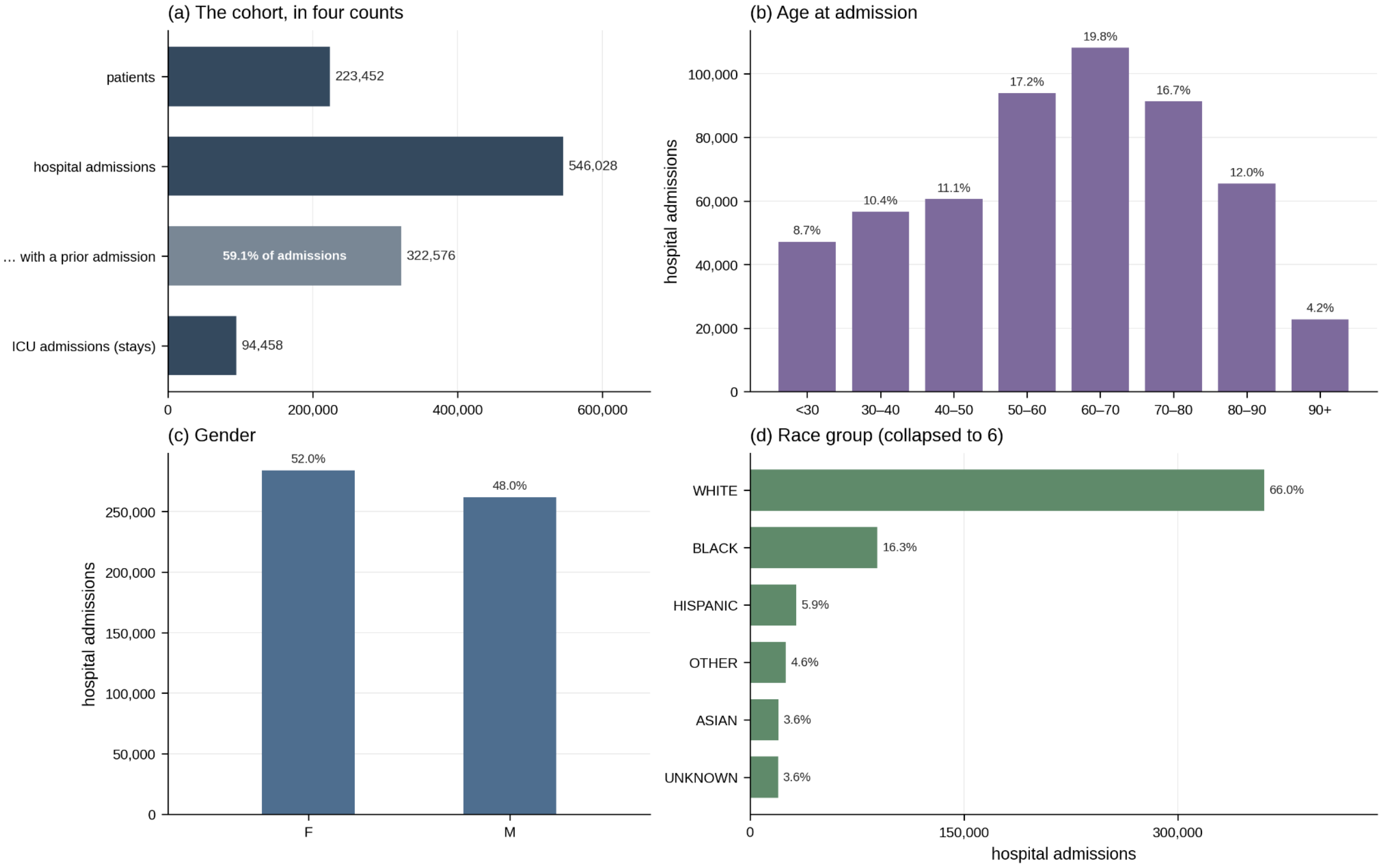

## b)

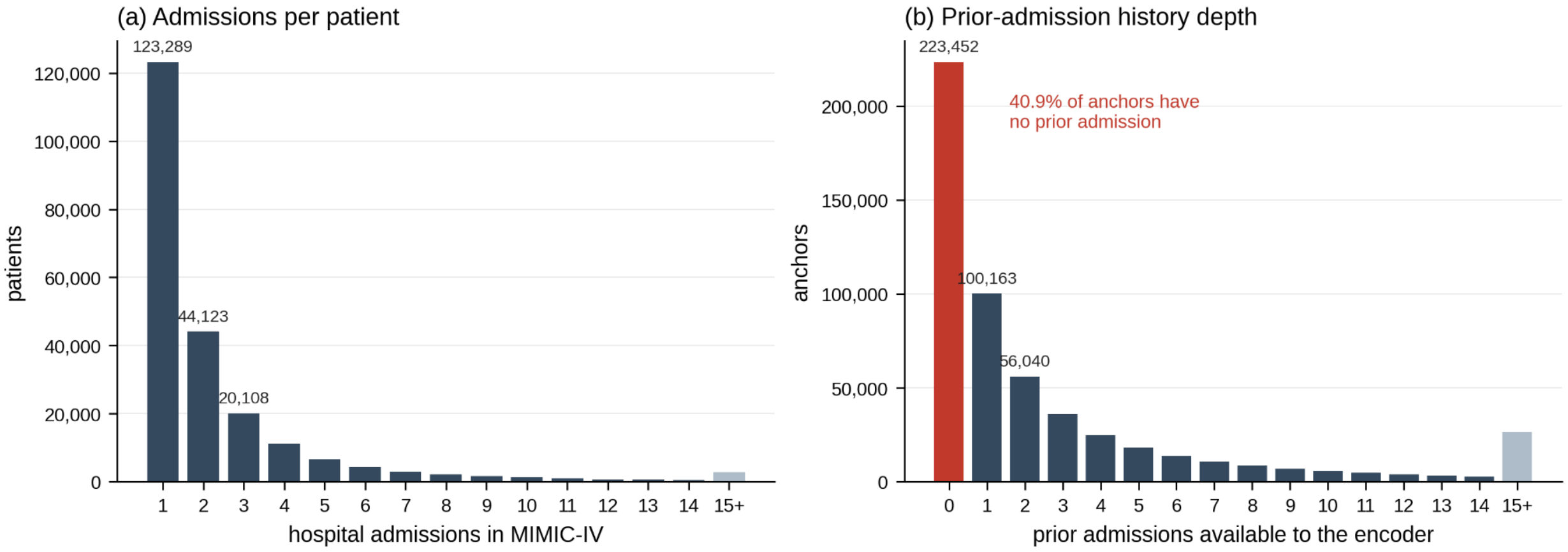

**Supplementary Figure 2 | Cohort composition, demographic background, and admission history.**

**a)** Cohort summary and admission-level demographic distributions. The cohort summary shows 223,452 patients, 546,028 hospital admissions, 322,576 admissions with at least one earlier admission (59.1%), and 94,458 ICU stays. These bars represent different units: ICU stays occurred within 85,242 hospital admissions, and 9,216 stays (9.8% of all ICU stays) were second or subsequent stays within the same admission. The demographic panels show age group at admission, recorded gender, and race group, represented by 17 demographic background tokens. The most frequent age group was 60–70 years (19.8%), and the mean age was 59.2 years. Female patients accounted for 52.0% of admissions. The race distribution was 66.0% White, 16.3% Black, 5.9% Hispanic, and 3.6% Asian and the remaining 8.2% comprised the other, unknown, and Native categories. **b)** Distributions of admissions per patient (223,452 patients) and earlier admissions per hospital-admission anchor (546,028 admissions). The most frequent values were one admission per patient and no earlier admission per anchor. Admissions without an earlier hospital admission accounted for 40.9% of anchors and are highlighted in red.

# Supplementary Figure 3

## a)

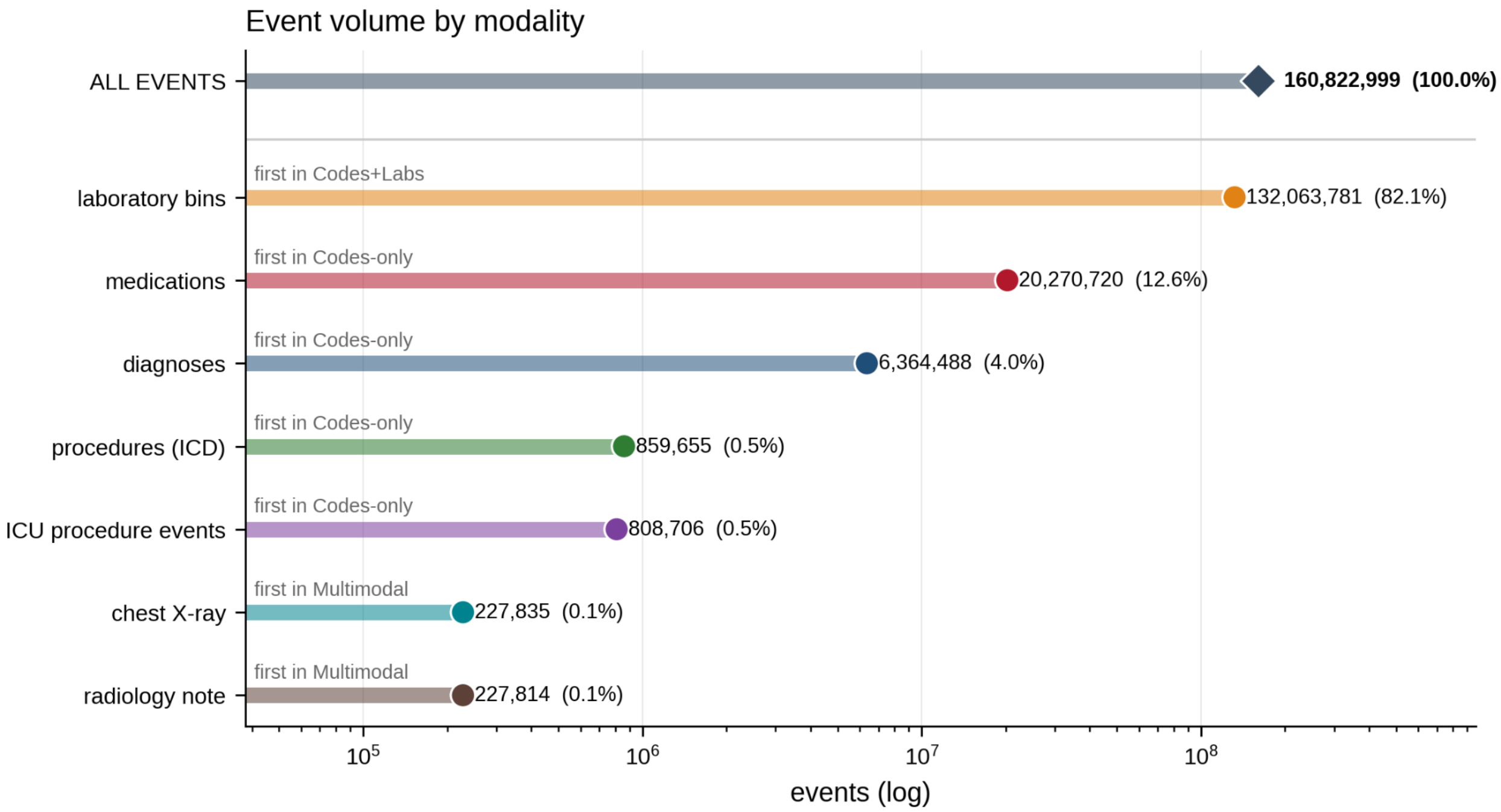

## b)

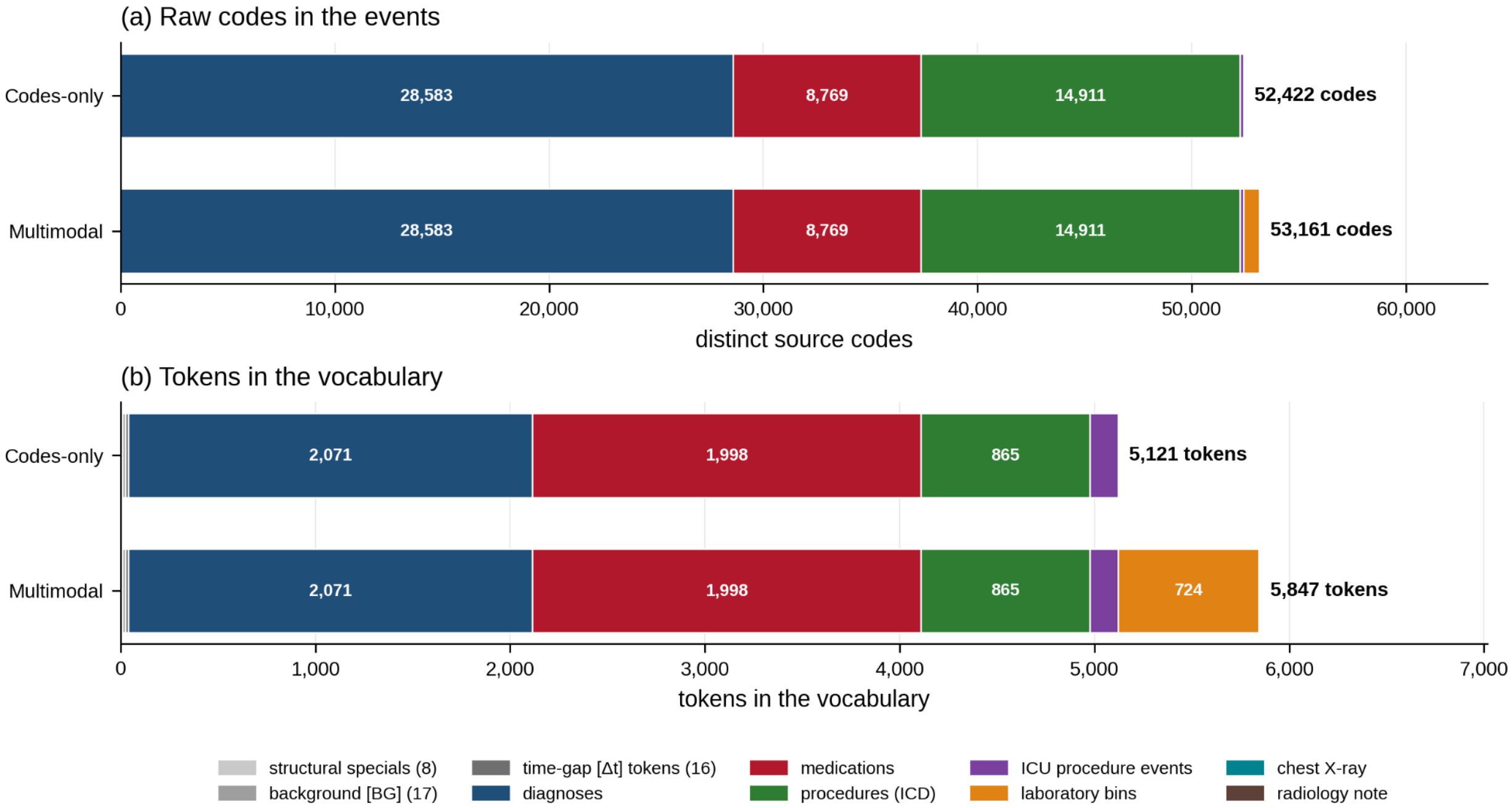

**Supplementary Figure 3 | Event composition and vocabulary construction.**

**a)** Distribution of the 160,822,999 events in the longitudinal event stream by modality, shown on a logarithmic scale. Laboratory measurements accounted for 82.1% of all events. The encoder in which each modality was first introduced is indicated beside the corresponding bar. **b)** Vocabulary composition at the source-category and retained-token stages for Codes-only and Multimodal. The upper chart summarizes the inputs to vocabulary construction, including raw source codes and candidate laboratory bins: 52,422 entries for Codes-only and 53,161 for Multimodal, including 28,583 raw diagnosis codes. The lower chart shows the retained vocabulary after ICD category mapping and rare-token filtering. Diagnosis codes were grouped into 2,684 version-specific three-character categories, of which 2,071 were retained. Of 737 candidate laboratory bins, 724 were retained. Tokens occurring fewer than 25 times were mapped to an unknown token. The final vocabularies contained 5,121 tokens for Codes-only, 5,845 for Codes+Labs, and 5,847 for Multimodal. Each vocabulary included 41 structural tokens: 8 special tokens, 17 demographic background tokens, and 16 time-gap tokens. The upper and lower charts use different horizontal scales.

# Supplementary Figure 4

## a)

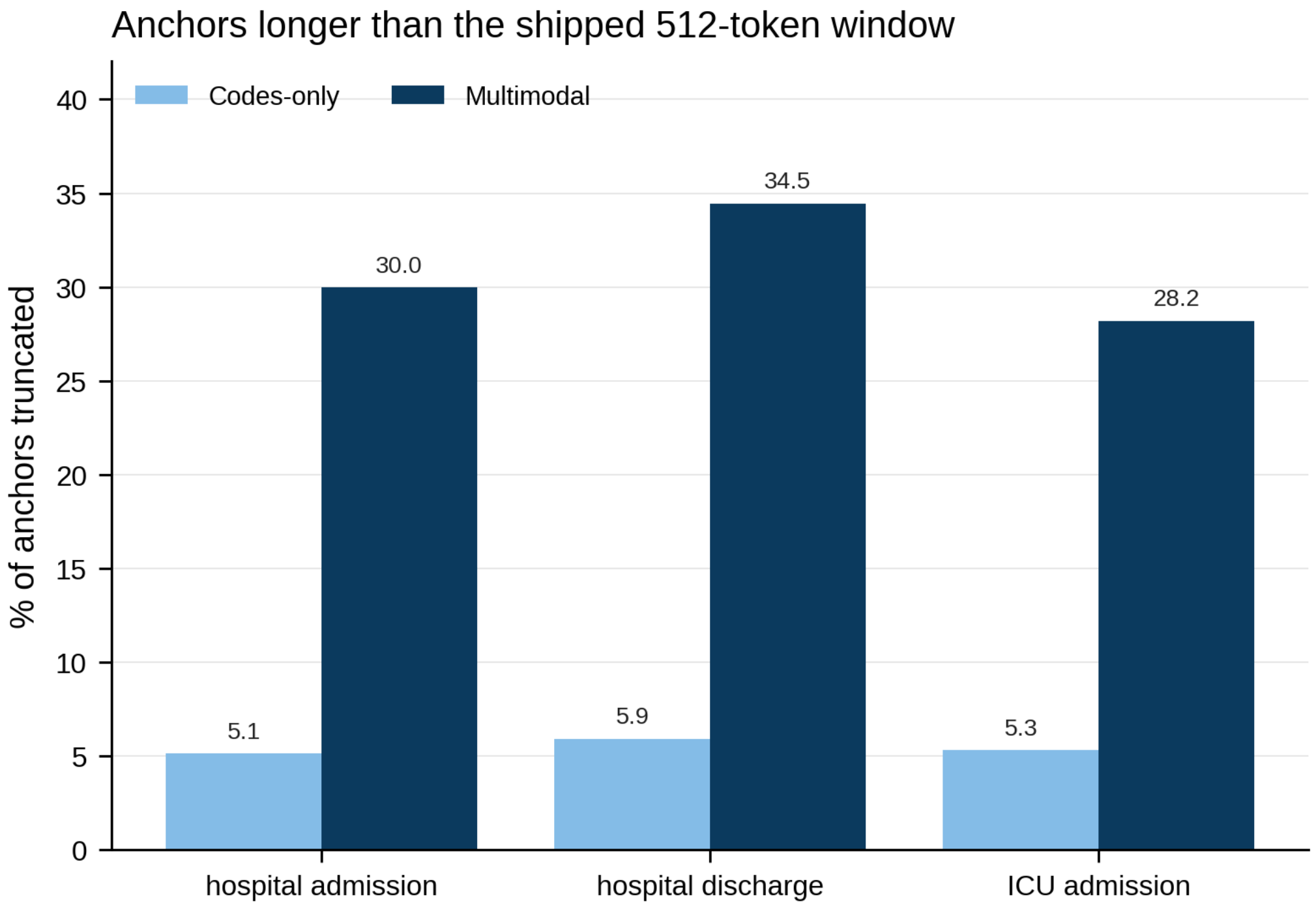

## b)

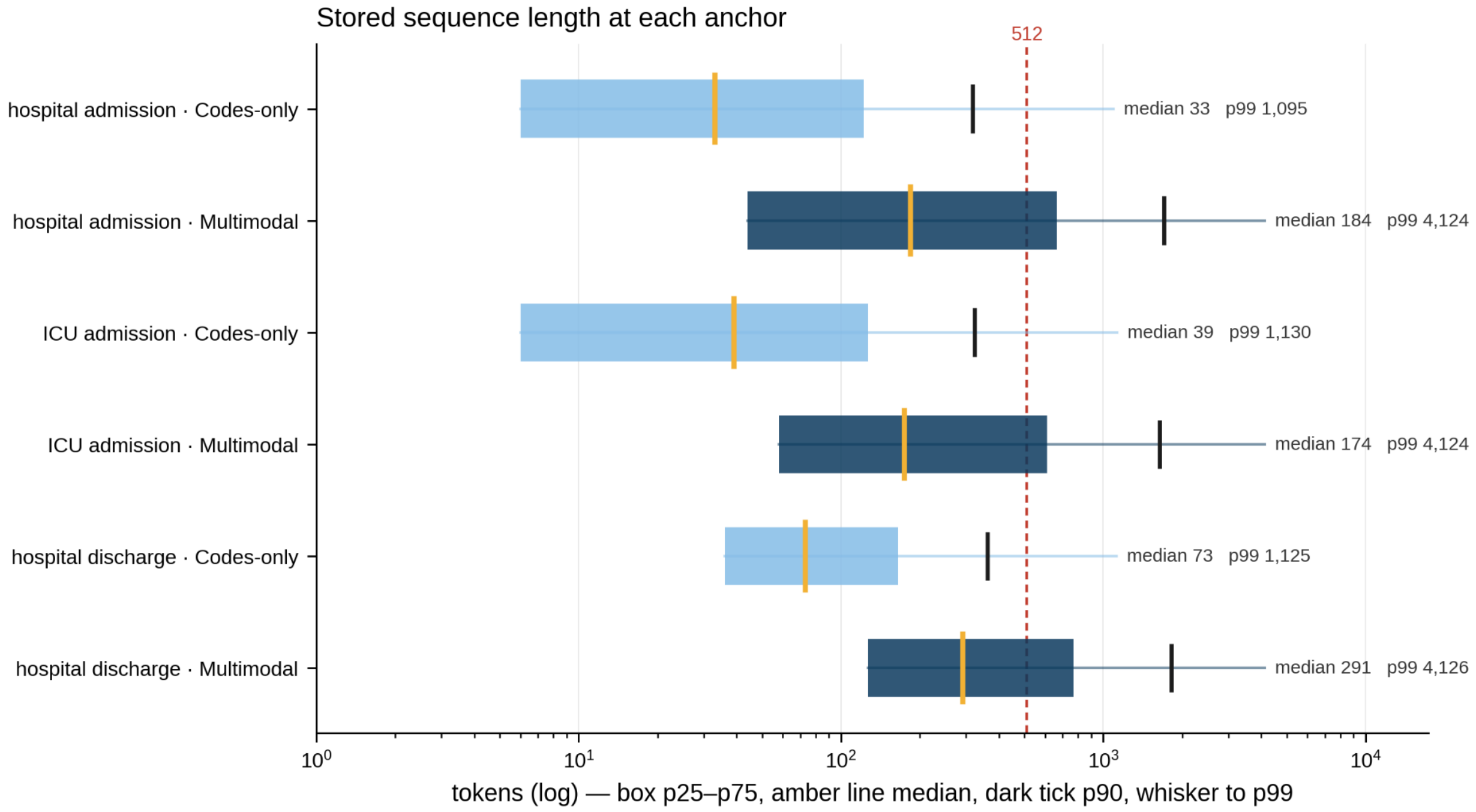

**Supplementary Figure 4 | Stored sequence length and context-window coverage.**
**a)** Proportion of stored histories exceeding the encoder's 512-token context window at each prediction anchor for Codes-only and Multimodal. The proportions were 5.1% and 30.0%, at hospital admission; 5.3% and 28.2% at ICU admission; and 5.9% and 34.5% at hospital discharge. The encoder used the most recent eligible context. **b)** Stored sequence-length distributions at hospital admission, ICU admission, and hospital discharge, with the median and 90th percentile indicated. The dashed line marks the 512-token encoder limit. Median sequence lengths for Codes-only were 33, 39, and 73 tokens at the three anchors, respectively. Corresponding medians for Multimodal were 184, 174, and 291 tokens.

# Supplementary Figure 5

**a)**

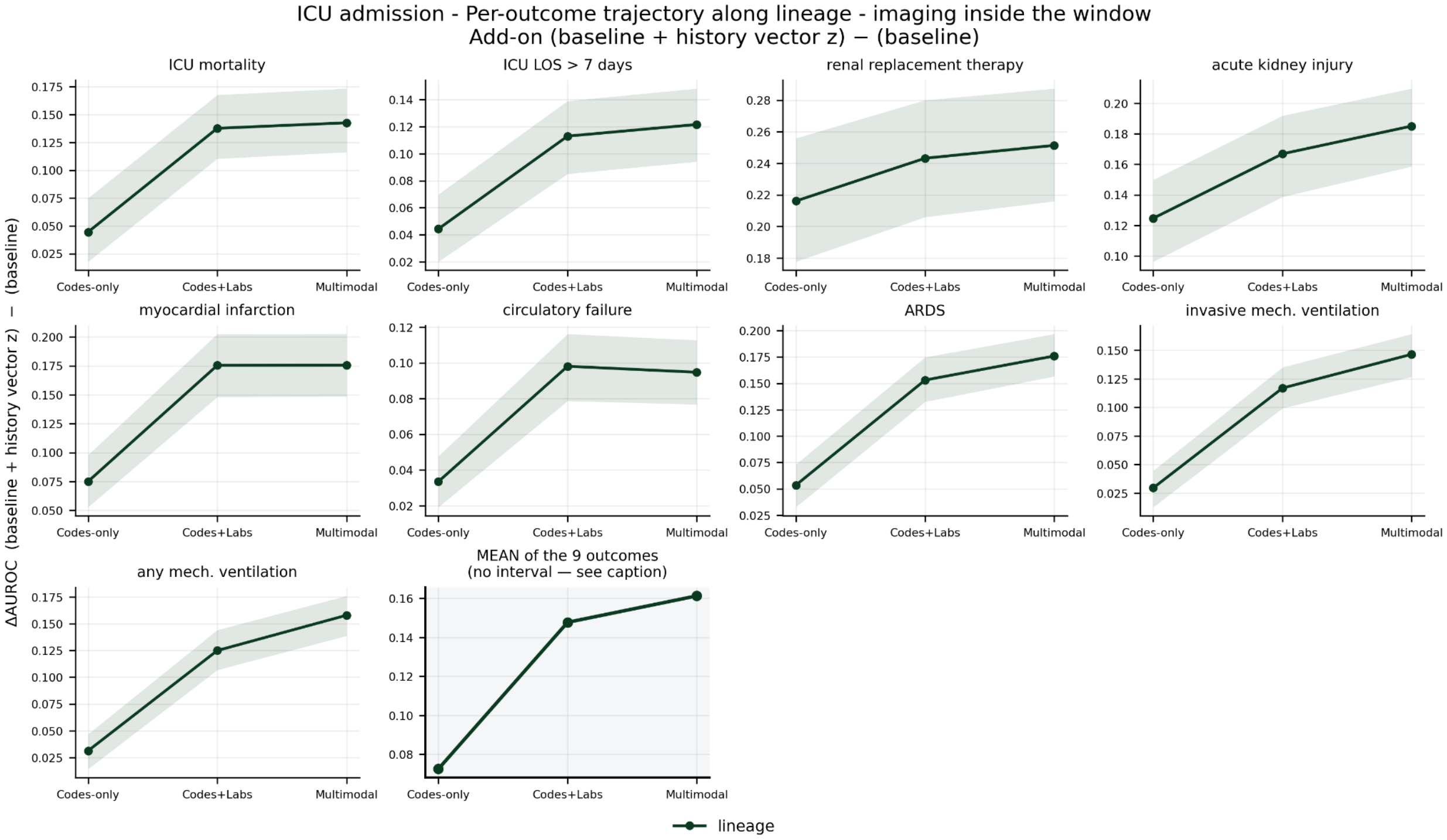

**b)**

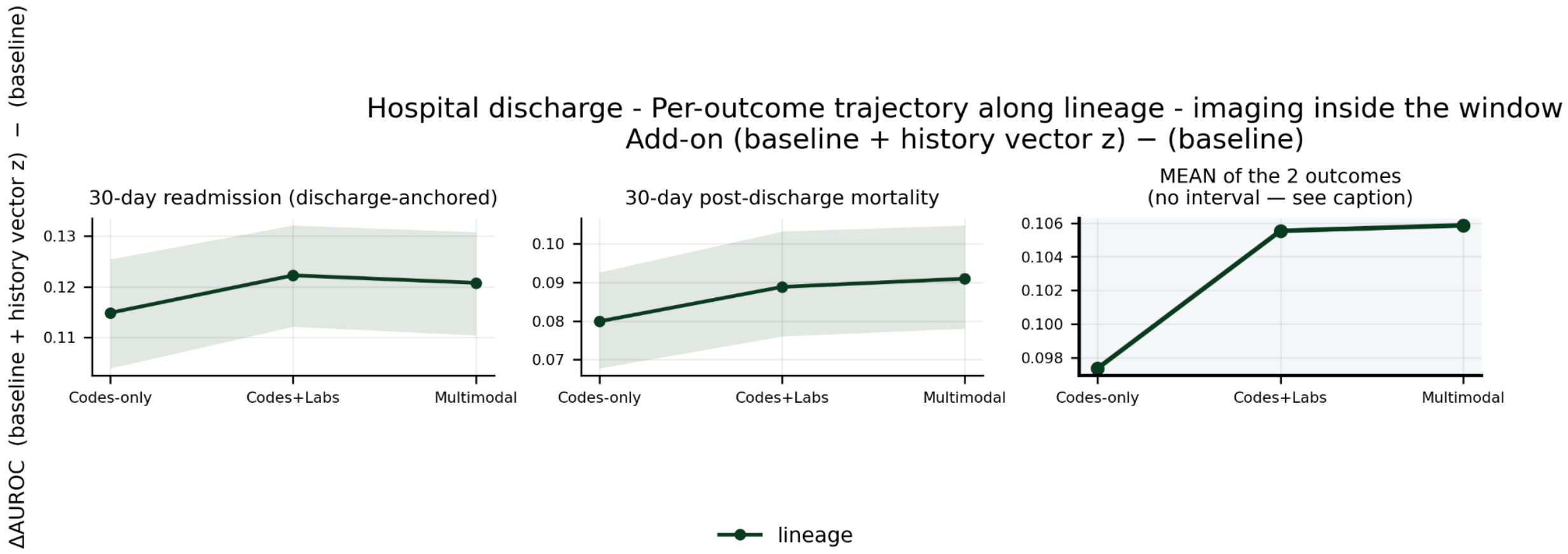

**Supplementary Figure 5 | Outcome-specific AUROC gains with increasingly rich history among patients with imaging in context at ICU admission and hospital discharge.**
Add-on change in AUROC on the held-out test set among patients with prior chest imaging retained within the 512-token encoder context. Results are shown for Codes-only, Codes+Labs, and Multimodal relative to the corresponding anchor-specific reference model. Each outcome is displayed separately, with 95% bootstrap confidence intervals for each encoder's improvement relative to the reference model. These intervals do not test pairwise differences between adjacent encoder variants. The final panel in each row shows the mean across outcomes.

**a)** ICU admission. Across nine outcomes, mean add-on AUROC improvement increased from +0.073 with Codes-only to +0.148 with Codes+Labs and +0.161 with Multimodal. For ICU mortality, the gain increased from +0.045 with Codes-only to +0.138 with Codes+Labs. The largest additional changes with Multimodal were observed for any mechanical ventilation (+0.033), invasive mechanical ventilation (+0.030), and ARDS (+0.023). The corresponding changes were +0.0001 for myocardial infarction and −0.003 for circulatory failure. **b)** Hospital discharge. Across the two discharge outcomes, mean add-on AUROC improvement increased from +0.097 with Codes-only to +0.106 with Codes+Labs and +0.106 with Multimodal. For 30-day readmission, the add-on improvements were +0.115, +0.122, and +0.121 across the three encoders, respectively. For 30-day post-discharge mortality, the corresponding values were +0.080, +0.089, and +0.091.

# Supplementary Figure 6

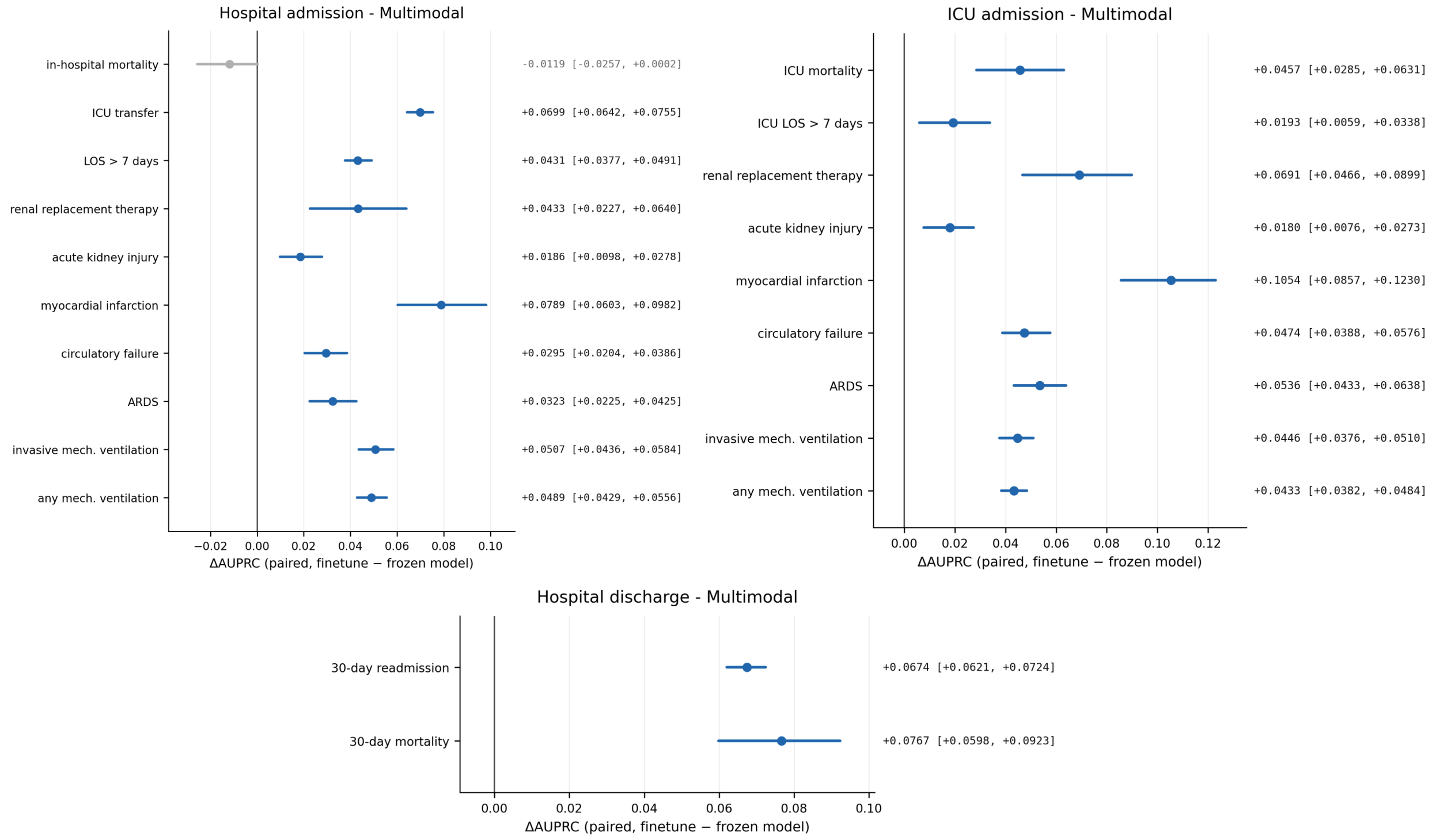

**Supplementary Figure 6 | AUPRC difference between outcome-specific fine-tuning and the frozen Multimodal probe across three prediction anchors.**
Paired differences in AUPRC on the held-out test set between the Multimodal encoder fine-tuned end to end for each outcome and the corresponding frozen Multimodal representation evaluated using a linear probe. Positive values favor fine-tuning and negative values favor the frozen probe. Error bars show 95% confidence intervals from 1,000 paired bootstrap resamples using the same resample indices for both models. Intervals excluding zero indicate a clear difference in the displayed direction and intervals including zero indicate no clear difference. Mean paired improvements were +0.040 at hospital admission, +0.050at ICU admission, and +0.072 at hospital discharge.

# Supplementary Figure 7

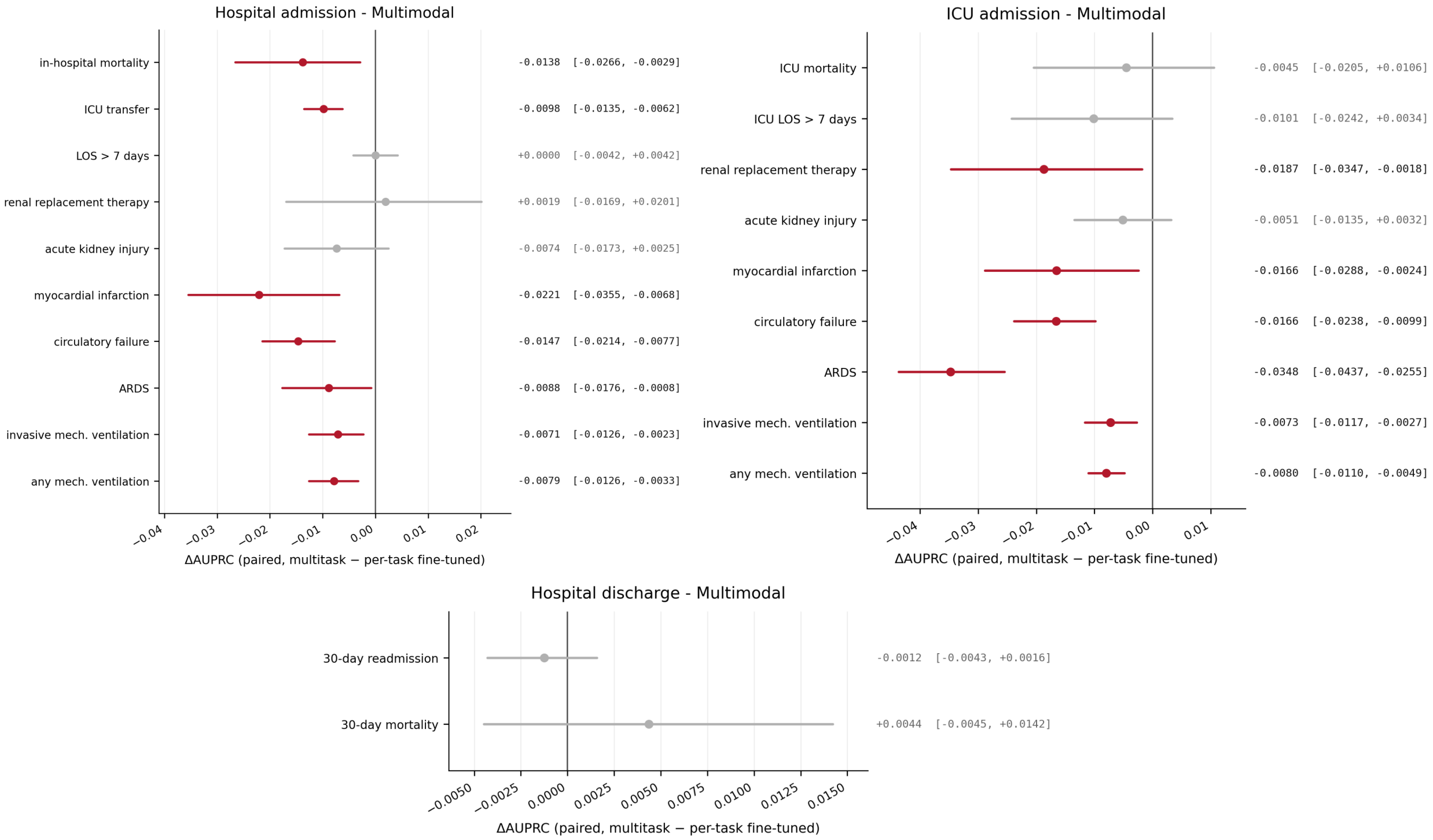

**Supplementary Figure 7 | AUPRC difference between multitask and outcome-specific fine-tuning across three prediction anchors.**
Paired differences in AUPRC on the held-out test set between one Multimodal multitask model per prediction anchor and separately fine-tuned Multimodal models for each outcome. Differences are calculated as multitask minus outcome-specific performance. Positive values favor multitask fine-tuning and negative values favor outcome-specific fine-tuning. Error bars show 95% confidence intervals from 1,000 paired bootstrap resamples using the same resample indices for both models. At hospital admission, the mean paired difference was −0.0089, seven of ten outcomes had intervals excluding zero, all in favor of outcome-specific fine-tuning. At ICU admission, the mean difference was −0.014, six of nine intervals excluded zero in favor of outcome-specific fine-tuning, with the largest difference observed for ARDS (−0.035). At hospital discharge, the mean difference was +0.002, but neither interval excluded zero. Across all 21 outcomes, 13 intervals excluded zero in favor of outcome-specific fine-tuning, eight included zero, and none favored multitask fine-tuning.

# Supplementary Figure 8

## a)

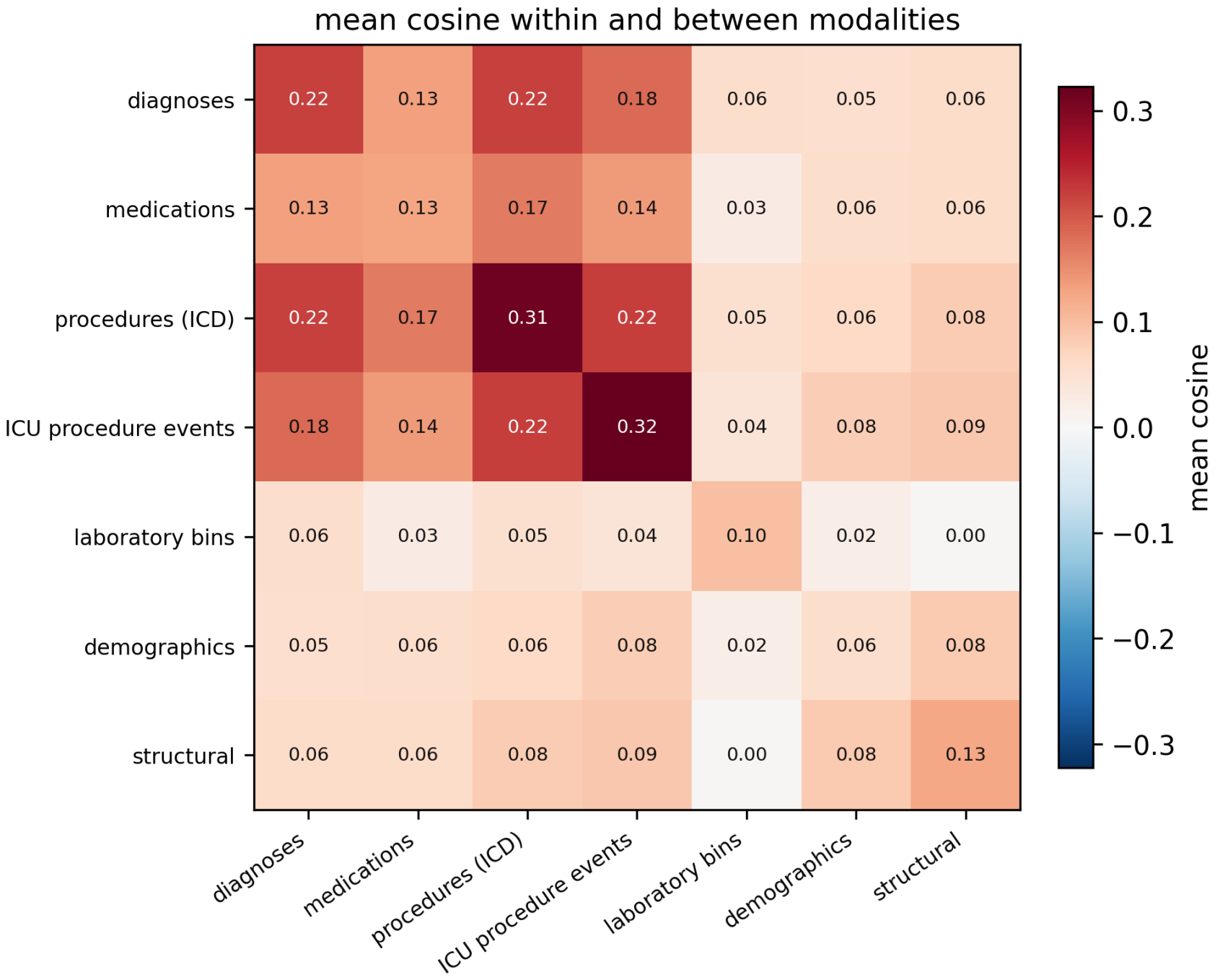

## b)

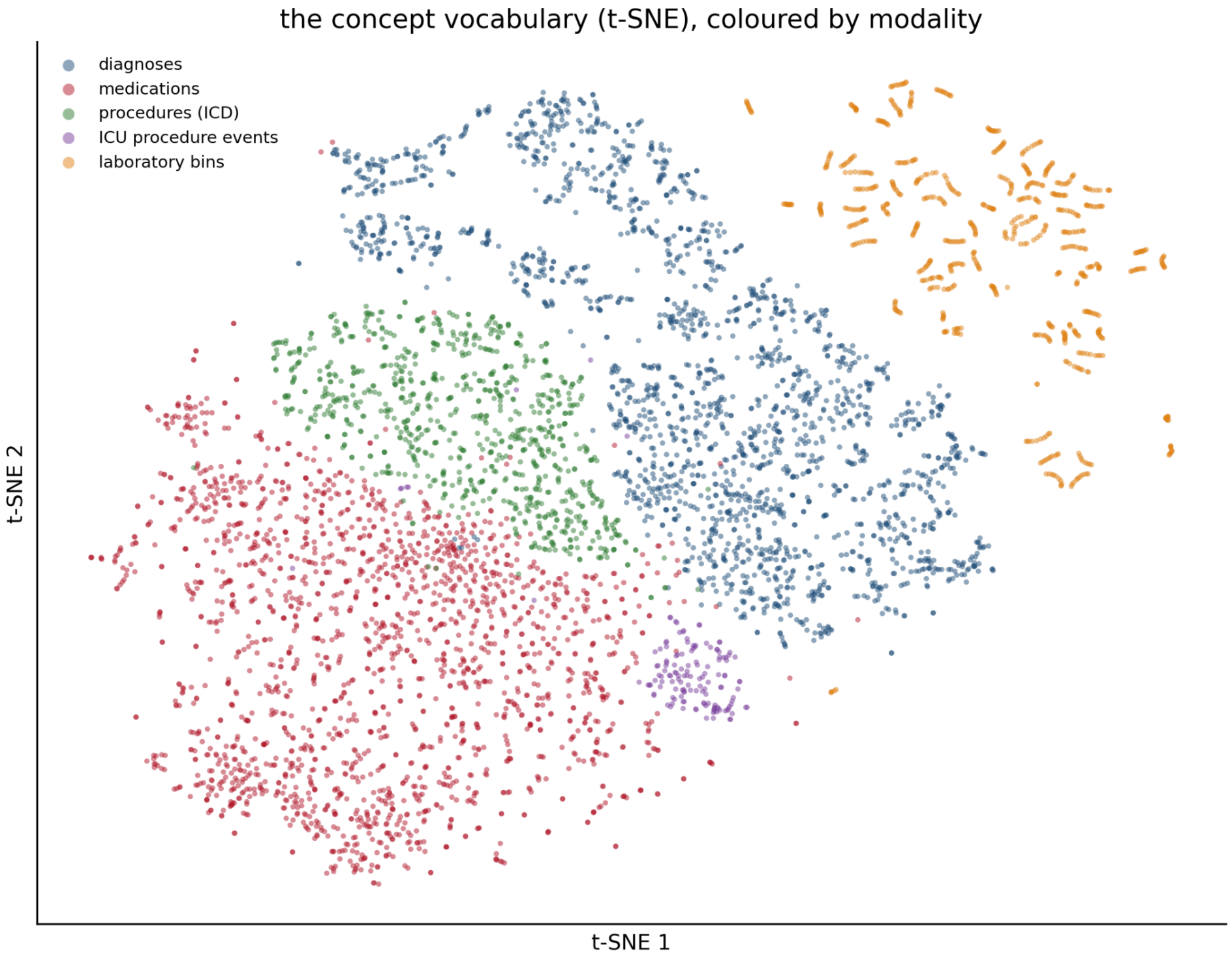

**Supplementary Figure 8 | Global organization of the Multimodal concept-embedding space.** The learned concept-embedding table of the Multimodal encoder was analyzed using cosine similarity in the original 256-dimensional space and low-dimensional visualization.

**a)** Mean cosine similarity within and between seven concept-token types, shown as a symmetric $7 \times 7$ matrix. Self-pairs were excluded from within-type estimates. Mean within-type cosine similarity was 0.31 for procedure codes, 0.32 for ICU procedure events, 0.22 for diagnoses, 0.13 for medications, and 0.10 for laboratory tokens. Procedure codes, ICU procedure events, and laboratory tokens were more similar to tokens of their own type than to tokens of any other type. Diagnosis embeddings showed similar mean similarity to diagnosis and procedure-code embeddings, while medication embeddings were more similar to procedure codes than to other medications. Across randomly paired concept tokens, the mean cosine similarity was 0.14, illustrating the anisotropy of the embedding space. Image and radiology-report token types each contained only a single marker token and therefore had no within-type pairwise similarity estimate.

**b)** t-SNE projection of 5,804 clinical concept tokens, with each point colored by token type. The 41 structural tokens and the image and radiology-report marker tokens are not shown. Token types occupy distinct regions of the projection, and laboratory-decile tokens from individual analytes often form short local trajectories.

# Supplementary Figure 9

## a)

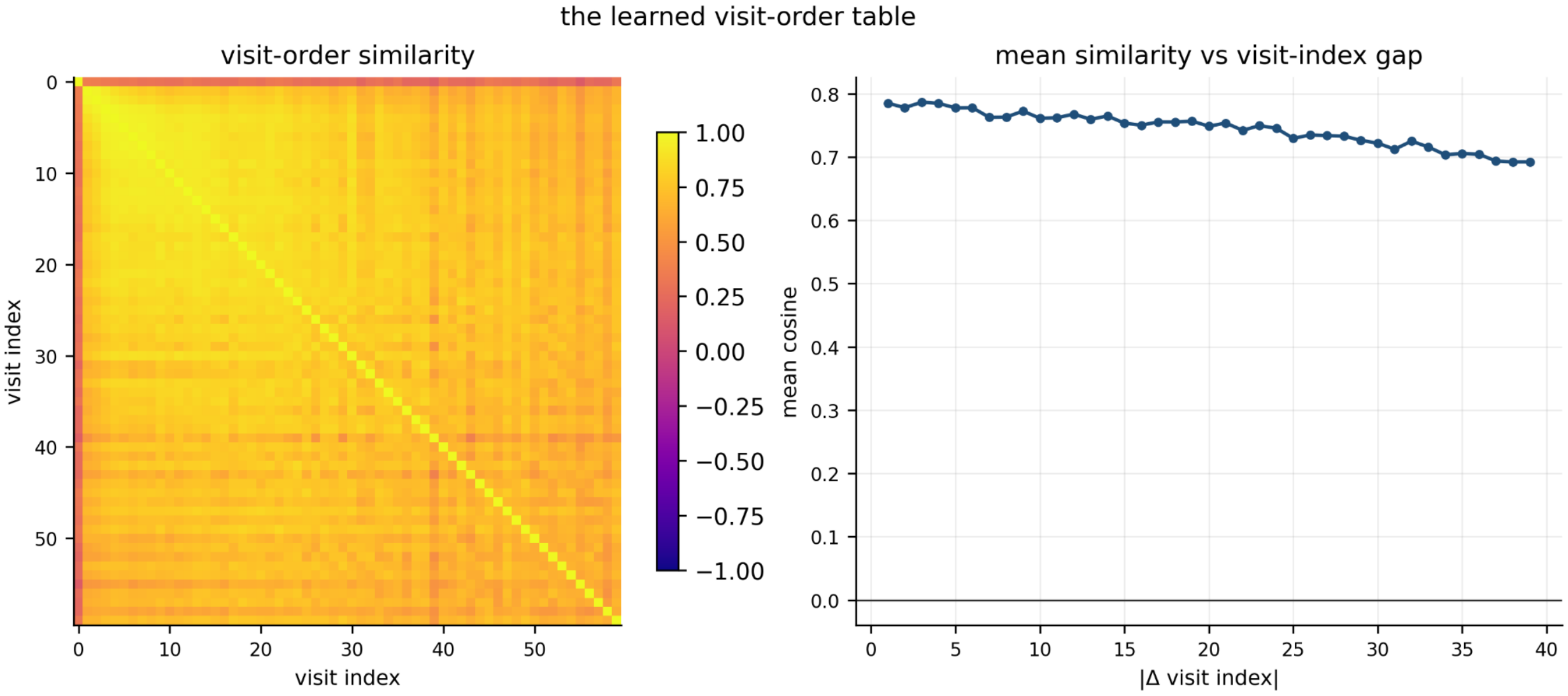

## b)

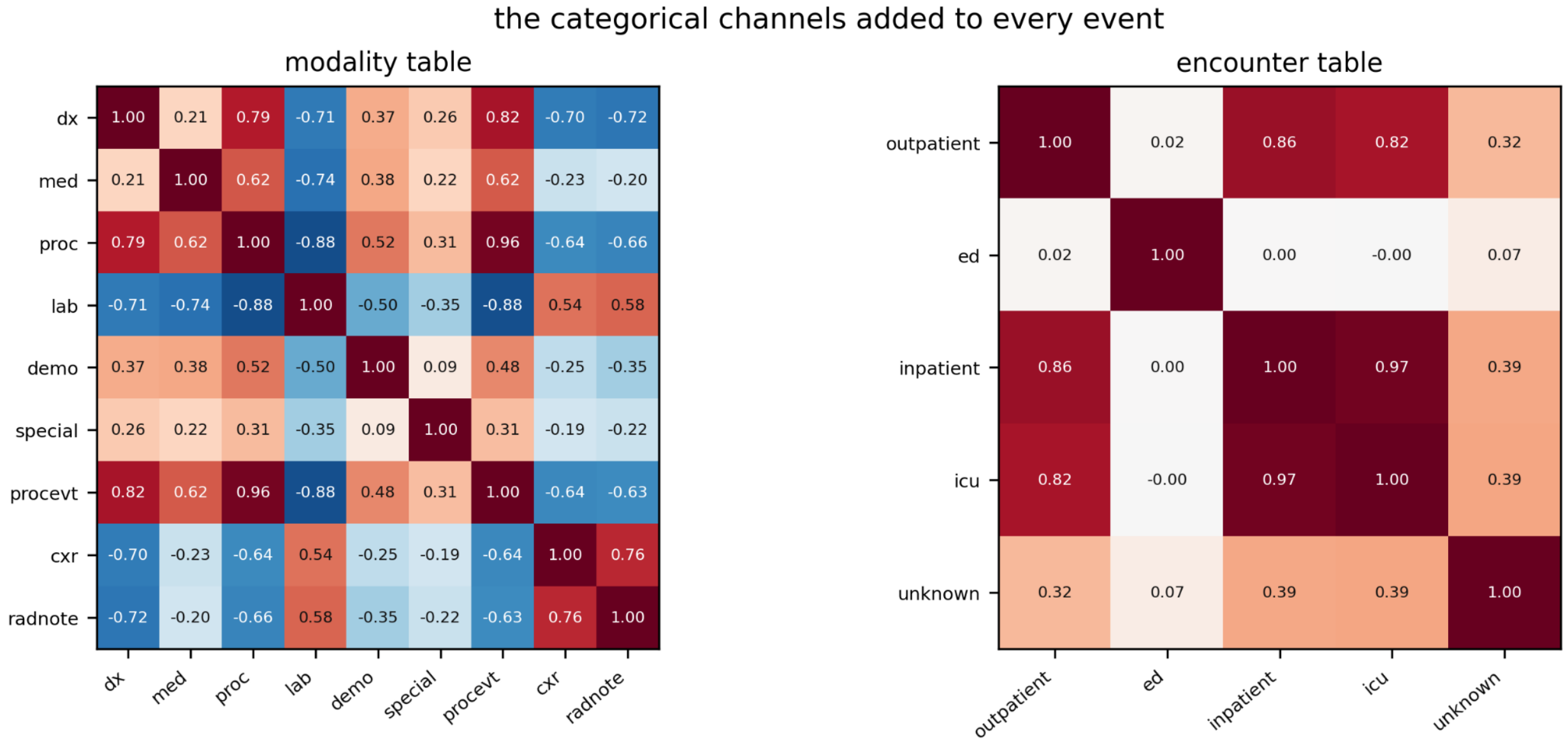

**Supplementary Figure 9 | Learned representations of visit order, modality, and encounter type.**
Embedding tables learned jointly with the Multimodal encoder and added to token representations alongside the concept embedding.

**a)** Visit-order embeddings. Pairwise cosine-similarity matrix for the first 60 visit-order embeddings and mean cosine similarity as a function of the absolute difference between visit indices. Mean similarity was 0.79 for a gap of one visit, reached 0.79 at a gap of three, and then generally decreased with increasing separation, reaching 0.69 at a gap of 39. The relationship indicates a broad decline in similarity with increasing distance in visit order, although it is not strictly monotonic at short gaps. **b)** Categorical embeddings. Pairwise cosine-similarity matrices for the nine modality embeddings and five encounter-type embeddings, displayed on a common scale from −1 to 1. The mean off-diagonal cosine similarity was −0.02 among modality embeddings and 0.38 among encounter-type embeddings, indicating greater separation among modality categories than among encounter types.

**Supplementary Table 1 |** Cohort characteristics and prediction-anchor summary

## A. Cohort characteristics

| Characteristic | Value |
| --- | --- |
| Hospital admissions, n | 546,028 |
| Patients, n | 223,452 |
| Admissions per patient, median (mean) | 1 (2.44) |
| Age at admission, years, median (mean) | 61 (59.2) |
| Female, % | 52.0 |
| Race, %<br>(White / Black / Hispanic / Asian / other or unknown) | 66.0 / 16.3 / 5.9 / 3.6 / 8.2 |
| Arrived through the emergency department, % | 69.5 |
| Hospital length of stay, days, median (mean) | 2.8 (4.8) |
| In-hospital mortality, % | 2.16 |
| At least one earlier hospital admission, % | 59.1 |
| At least one earlier chest radiograph in the record, % | 26.8 |
| Patient split, train / validation / test | 75% / 10% / 15% of patients<br>408,693 / 54,530 / 82,805 admissions |

## B. Prediction anchors

| Characteristic | Hospital admission | ICU admission | Hospital discharge |
| --- | --- | --- | --- |
| **Prediction unit** | One hospital admission | One ICU stay | One live hospital discharge |
| **Number of anchors** | 546,028 | 94,458 | 534,227 |
| **Eligible input history** | Events before admission from earlier admissions and records not linked to an admission. Excludes index- and later-admission events. | Eligible prior history plus index-admission events before ICU entry, with modality-specific timing safeguards. | All events up to and including discharge, including the full index hospitalization. |
| **Primary outcomes** | 10 | 9 | 2 |
| **Reference model and variables** | Age, gender, race, insurance, marital status, admission type, emergency-department arrival. | Admission reference variables plus first ICU unit and time from hospital admission to ICU entry. | Admission reference variables plus hospital length of stay and discharge disposition. |
| **Stored history, median tokens (Codes-only / Multimodal)** | 33 / 184 | 39 / 174 | 73 / 291 |

| Characteristic | Hospital admission | ICU admission | Hospital discharge |
| --- | --- | --- | --- |
| **Multimodal histories exceeding 512 tokens, %** | 30.0 | 28.2 | 34.5 |

# **Supplementary Table 2 |** Outcome eligibility and prevalence at each prediction anchor

## A. Hospital admission

| Outcome | Eligible | Positive | % |
|---|---|---|---|
| In-hospital mortality | 546,028 | 11,801 | 2.16 |
| Hospital LOS >7 days | 546,028 | 97,783 | 17.91 |
| ICU transfer | 546,028 | 85,242 | 15.61 |
| Invasive mechanical ventilation | 83,090 | 34,487 | 41.51 |
| Any mechanical ventilation | 83,090 | 37,323 | 44.92 |
| ARDS | 83,090 | 22,595 | 27.21 |
| Circulatory failure | 83,090 | 30,188 | 36.33 |
| Myocardial infarction | 83,090 | 9,122 | 10.98 |
| Acute kidney injury | 83,090 | 13,867 | 16.69 |
| Renal replacement therapy | 83,090 | 5,413 | 6.51 |

## B. ICU admission

| Outcome | Eligible | Positive | % |
|---|---|---|---|
| ICU mortality | 94,444 | 7,329 | 7.76 |
| ICU LOS >7 days | 94,444 | 11,171 | 11.83 |
| Invasive mechanical ventilation | 92,102 | 36,378 | 39.50 |
| Any mechanical ventilation | 92,102 | 39,560 | 42.95 |
| ARDS | 92,102 | 23,685 | 25.74 |
| Circulatory failure | 92,102 | 31,971 | 34.71 |
| Myocardial infarction | 92,102 | 9,439 | 10.25 |
| Acute kidney injury | 92,102 | 14,939 | 16.22 |
| Renal replacement therapy | 92,102 | 6,030 | 6.55 |

## C. Hospital discharge

| Outcome | Eligible | Positive | % |
|---|---|---|---|
| 30-day readmission | 534,227 | 109,343 | 20.47 |
| 30-day post-discharge mortality | 534,196 | 12,717 | 2.38 |

Eligible is the number of prediction anchors for which the outcome was defined.
Prevalence % = positive / eligible * 100.
Abbreviations: ARDS, acute respiratory distress syndrome; ICU, intensive care unit; LOS, length of stay.

# **Supplementary Table 3 |** AUROC of five approaches across 21 outcomes at three prediction anchors

## A. Hospital admission

| Outcome | Prevalence | Reference | Frozen probe | Add-on | Per-outcome fine-tuning | Multitask fine-tuning |
|---|---|---|---|---|---|---|
| In-hospital mortality | 2.2 % | 0.814<br>(0.806–0.823) | 0.892<br>(0.885–0.899) | **0.907**<br>**(0.901–0.913)** | 0.885<br>(0.878–0.892) | 0.878<br>(0.871–0.885) |
| ICU transfer | 15.6 % | 0.765<br>(0.761–0.769) | 0.824<br>(0.820–0.828) | **0.869**<br>**(0.866–0.872)** | 0.848<br>(0.845–0.852) | 0.847<br>(0.844–0.851) |
| LOS > 7 days | 18.0 % | 0.742<br>(0.738–0.745) | 0.746<br>(0.742–0.749) | **0.811**<br>**(0.808–0.814)** | 0.768<br>(0.764–0.772) | 0.769<br>(0.765–0.773) |
| Renal replacement therapy | 6.8 % | 0.652<br>(0.635–0.669) | 0.872<br>(0.859–0.884) | 0.877<br>(0.865–0.889) | **0.881**<br>**(0.869–0.893)** | 0.881<br>(0.869–0.893) |
| Acute kidney injury | 17.5 % | 0.595<br>(0.581–0.608) | 0.758<br>(0.747–0.770) | 0.766<br>(0.755–0.777) | **0.771**<br>**(0.760–0.782)** | 0.766<br>(0.755–0.778) |
| Myocardial infarction | 11.1 % | 0.641<br>(0.626–0.656) | 0.789<br>(0.775–0.802) | 0.797<br>(0.784–0.810) | **0.812**<br>**(0.798–0.825)** | 0.803<br>(0.790–0.816) |
| Circulatory failure | 36.1 % | 0.614<br>(0.605–0.625) | 0.697<br>(0.688–0.706) | 0.712<br>(0.703–0.720) | **0.719**<br>**(0.709–0.727)** | 0.711<br>(0.702–0.720) |
| ARDS | 27.5 % | 0.611<br>(0.600–0.623) | 0.698<br>(0.688–0.708) | 0.709<br>(0.699–0.720) | **0.721**<br>**(0.712–0.730)** | 0.716<br>(0.707–0.725) |
| Invasive mechanical ventilation | 41.4 % | 0.660<br>(0.650–0.670) | 0.739<br>(0.730–0.748) | 0.753<br>(0.744–0.761) | **0.779**<br>**(0.770–0.787)** | 0.772<br>(0.763–0.781) |
| Any mechanical ventilation | 44.8 % | 0.655<br>(0.645–0.664) | 0.737<br>(0.728–0.746) | 0.751<br>(0.743–0.760) | **0.779**<br>**(0.770–0.787)** | 0.770<br>(0.762–0.779) |
| **Mean across 10 outcomes** | | **0.675** | **0.775** | **0.795** | **0.796** | **0.791** |

## B. ICU admission

| Outcome | Prevalence | Reference | Frozen probe | Add-on | Per-outcome fine-tuning | Multitask fine-tuning |
|---|---|---|---|---|---|---|
| ICU mortality | 7.9 % | 0.724<br>(0.709–0.737) | 0.822<br>(0.811–0.834) | 0.836<br>(0.825–0.846) | 0.838<br>(0.826–0.849) | **0.841**<br>**(0.830–0.852)** |
| ICU LOS > 7 days | 12.1 % | 0.644<br>(0.629–0.657) | 0.716<br>(0.703–0.727) | **0.739**<br>**(0.727–0.750)** | 0.734<br>(0.722–0.745) | 0.729<br>(0.717–0.741) |
| Renal replacement therapy | 6.8 % | 0.720<br>(0.704–0.737) | 0.917<br>(0.907–0.926) | 0.919<br>(0.910–0.928) | **0.925**<br>**(0.915–0.934)** | 0.921<br>(0.911–0.930) |
| Acute kidney injury | 17.0 % | 0.651<br>(0.640–0.663) | 0.807<br>(0.798–0.817) | 0.812<br>(0.802–0.822) | **0.813**<br>**(0.804–0.823)** | 0.808<br>(0.799–0.819) |
| Myocardial infarction | 10.4 % | 0.722<br>(0.707–0.735) | 0.842<br>(0.832–0.854) | 0.851<br>(0.841–0.862) | **0.873**<br>**(0.863–0.884)** | 0.873<br>(0.863–0.882) |
| Circulatory failure | 34.4 % | 0.681<br>(0.672–0.691) | 0.754<br>(0.746–0.762) | 0.765<br>(0.757–0.773) | **0.779**<br>**(0.771–0.786)** | 0.776<br>(0.768–0.784) |
| ARDS | 26.0 % | 0.656<br>(0.646–0.666) | 0.758<br>(0.749–0.767) | 0.770<br>(0.761–0.778) | **0.789**<br>**(0.781–0.797)** | 0.775<br>(0.767–0.784) |
| Invasive mechanical ventilation | 39.5 % | 0.733<br>(0.724–0.741) | 0.818<br>(0.810–0.824) | 0.834<br>(0.827–0.841) | **0.856**<br>**(0.849–0.862)** | 0.848<br>(0.841–0.855) |
| Any mechanical ventilation | 42.8 % | 0.724<br>(0.715–0.731) | 0.815<br>(0.807–0.822) | 0.830<br>(0.823–0.836) | **0.852**<br>**(0.845–0.858)** | 0.844<br>(0.837–0.851) |

| Outcome | Prevalence | Reference | Frozen probe | Add-on | Per-outcome fine-tuning | Multitask fine-tuning |
| --- | --- | --- | --- | --- | --- | --- |
| **Mean across 9 outcomes** | | **0.695** | **0.805** | **0.817** | **0.829** | **0.824** |

## C. Hospital discharge

| Outcome | Prevalence | Reference | Frozen probe | Add-on | Per-outcome fine-tuning | Multitask fine-tuning |
| --- | --- | --- | --- | --- | --- | --- |
| 30-day readmission | 20.5 % | 0.622<br>(0.618–0.627) | 0.732<br>(0.728–0.737) | 0.740<br>(0.735–0.744) | 0.765<br>(0.761–0.769) | **0.766**<br>**(0.761–0.770)** |
| 30-day post-discharge mortality | 2.5 % | 0.869<br>(0.861–0.878) | 0.931<br>(0.925–0.936) | 0.935<br>(0.930–0.940) | **0.936**<br>**(0.930–0.941)** | 0.935<br>(0.929–0.940) |
| **Mean across 2 outcomes** | | **0.746** | **0.832** | **0.837** | **0.850** | **0.850** |

# **Supplementary Table 4 |** AUPRC of five approaches across 21 outcomes at three prediction anchors

## A. Hospital admission

| Outcome | Prevalence | Reference | Frozen probe | Add-on | Per-outcome fine-tuning | Multitask fine-tuning |
|---|---|---|---|---|---|---|
| In-hospital mortality | 2.2 % | 0.112<br>(0.101–0.125) | 0.248<br>(0.228–0.270) | **0.263**<br>**(0.242–0.284)** | 0.236<br>(0.219–0.258) | 0.222<br>(0.205–0.243) |
| ICU transfer | 15.6 % | 0.369<br>(0.360–0.377) | 0.526<br>(0.517–0.535) | 0.589<br>(0.580–0.598) | **0.596**<br>**(0.589–0.604)** | 0.586<br>(0.578–0.595) |
| LOS > 7 days | 18.0 % | 0.327<br>(0.321–0.334) | 0.376<br>(0.369–0.383) | **0.434**<br>**(0.426–0.442)** | 0.419<br>(0.411–0.427) | 0.419<br>(0.411–0.427) |
| Renal replacement therapy | 6.8 % | 0.123<br>(0.110–0.139) | 0.436<br>(0.400–0.473) | 0.443<br>(0.408–0.479) | 0.479<br>(0.444–0.516) | **0.481**<br>**(0.443–0.518)** |
| Acute kidney injury | 17.5 % | 0.232<br>(0.220–0.247) | 0.451<br>(0.430–0.475) | 0.457<br>(0.436–0.481) | **0.470**<br>**(0.446–0.491)** | 0.462<br>(0.440–0.486) |
| Myocardial infarction | 11.1 % | 0.166<br>(0.156–0.179) | 0.386<br>(0.356–0.415) | 0.393<br>(0.364–0.422) | **0.465**<br>**(0.437–0.491)** | 0.443<br>(0.415–0.471) |
| Circulatory failure | 36.1 % | 0.455<br>(0.441–0.471) | 0.568<br>(0.554–0.583) | 0.577<br>(0.563–0.591) | **0.598**<br>**(0.583–0.613)** | 0.583<br>(0.568–0.597) |
| ARDS | 27.5 % | 0.370<br>(0.355–0.386) | 0.479<br>(0.463–0.497) | 0.488<br>(0.471–0.506) | **0.512**<br>**(0.496–0.528)** | 0.503<br>(0.488–0.521) |
| Invasive mechanical ventilation | 41.4 % | 0.565<br>(0.550–0.580) | 0.697<br>(0.684–0.710) | 0.708<br>(0.696–0.721) | **0.747**<br>**(0.737–0.759)** | 0.740<br>(0.728–0.752) |
| Any mechanical ventilation | 44.8 % | 0.596<br>(0.581–0.610) | 0.722<br>(0.711–0.734) | 0.734<br>(0.722–0.745) | **0.771**<br>**(0.761–0.781)** | 0.763<br>(0.753–0.773) |
| **Mean across 10 outcomes** | | **0.332** | **0.489** | **0.509** | **0.529** | **0.520** |

## B. ICU admission

| Outcome | Prevalence | Reference | Frozen probe | Add-on | Per-outcome fine-tuning | Multitask fine-tuning |
|---|---|---|---|---|---|---|
| ICU mortality | 7.9 % | 0.180<br>(0.164–0.200) | 0.322<br>(0.295–0.350) | 0.343<br>(0.317–0.371) | **0.367**<br>**(0.340–0.399)** | 0.363<br>(0.336–0.395) |
| ICU LOS > 7 days | 12.1 % | 0.214<br>(0.199–0.233) | 0.239<br>(0.224–0.256) | **0.282**<br>**(0.264–0.303)** | 0.258<br>(0.242–0.276) | 0.248<br>(0.232–0.267) |
| Renal replacement therapy | 6.8 % | 0.167<br>(0.150–0.189) | 0.534<br>(0.498–0.570) | 0.543<br>(0.508–0.578) | **0.603**<br>**(0.570–0.638)** | 0.585<br>(0.550–0.620) |
| Acute kidney injury | 17.0 % | 0.266<br>(0.252–0.281) | 0.525<br>(0.503–0.547) | 0.529<br>(0.508–0.552) | **0.543**<br>**(0.522–0.565)** | 0.538<br>(0.517–0.560) |
| Myocardial infarction | 10.4 % | 0.259<br>(0.238–0.281) | 0.464<br>(0.438–0.494) | 0.487<br>(0.460–0.515) | **0.570**<br>**(0.544–0.596)** | 0.553<br>(0.527–0.580) |
| Circulatory failure | 34.4 % | 0.513<br>(0.499–0.528) | 0.617<br>(0.603–0.633) | 0.628<br>(0.614–0.642) | **0.665**<br>**(0.652–0.678)** | 0.648<br>(0.634–0.663) |
| ARDS | 26.0 % | 0.394<br>(0.378–0.409) | 0.522<br>(0.504–0.540) | 0.536<br>(0.518–0.553) | **0.576**<br>**(0.559–0.593)** | 0.541<br>(0.525–0.558) |
| Invasive mechanical ventilation | 39.5 % | 0.670<br>(0.656–0.684) | 0.781<br>(0.771–0.791) | 0.800<br>(0.791–0.810) | **0.825**<br>**(0.816–0.834)** | 0.818<br>(0.808–0.828) |
| Any mechanical ventilation | 42.8 % | 0.687<br>(0.675–0.700) | 0.801<br>(0.792–0.811) | 0.817<br>(0.809–0.826) | **0.845**<br>**(0.837–0.852)** | 0.837<br>(0.828–0.844) |

| Outcome | Prevalence | Reference | Frozen<br>probe | Add-on | Per-outcome<br>fine-tuning | Multitask<br>fine-tuning |
| --- | --- | --- | --- | --- | --- | --- |
| **Mean across 9 outcomes** | | **0.372** | **0.534** | **0.552** | **0.584** | **0.570** |

## C. Hospital discharge

| Outcome | Prevalence | Reference | Frozen<br>probe | Add-on | Per-outcome<br>fine-tuning | Multitask<br>fine-tuning |
| --- | --- | --- | --- | --- | --- | --- |
| 30-day readmission | 20.5 % | 0.289<br>(0.283–0.295) | 0.426<br>(0.418–0.434) | 0.436<br>(0.428–0.444) | **0.493**<br>**(0.485–0.501)** | 0.492<br>(0.484–0.499) |
| 30-day post-discharge mortality | 2.5 % | 0.338<br>(0.316–0.362) | 0.407<br>(0.384–0.432) | 0.481<br>(0.458–0.506) | 0.484<br>(0.459–0.507) | **0.488**<br>**(0.464–0.510)** |
| **Mean across 2 outcomes** | | **0.313** | **0.416** | **0.459** | **0.488** | **0.490** |